\documentclass[twoside,11pt]{article}
\usepackage[T1]{fontenc}
\usepackage{lmodern}
\usepackage{amsmath,mathtools,amssymb,graphicx}
\usepackage[preprint,nohyperref]{jmlr2e}
\usepackage{microtype,xurl,needspace}
\usepackage[hidelinks,bookmarksnumbered]{hyperref}

\hypersetup{
  pdftitle={Smooth and Stable Spurious Critical Points of the Sliced-Wasserstein Loss},
  pdfauthor={Beomjun Choi, Geuntaek Seo},
  pdfsubject={Critical points and Lyapunov stability for the squared sliced-Wasserstein loss},
  pdfkeywords={sliced-Wasserstein distance, critical points, Lyapunov stability, Radon transform}
}

\providecommand{\proofname}{Proof}
\renewenvironment{proof}
  {\par\noindent{\normalfont\bfseries\proofname}\enspace\ignorespaces}
  {\unskip\nobreak\hfill\quad\BlackBox\par\addvspace{2mm}}

\newtheorem{flowdefinition}{Definition}

\newcommand{\R}{\mathbb R}
\newcommand{\E}{\mathbb E}
\newcommand{\SW}{\operatorname{SW}}
\newcommand{\Id}{\operatorname{Id}}
\newcommand{\supp}{\operatorname{supp}}
\newcommand{\dd}{\,\mathrm d}
\newcommand{\Rad}{\mathcal R}
\newcommand{\D}{\mathcal D}
\newcommand{\cP}{\mathcal P}
\newcommand{\av}[1]{\overline{#1}}
\newcommand{\ang}{\mathbb S^1}
\newcommand{\br}[1]{\langle #1\rangle}
\newcommand{\norm}[1]{\lVert #1\rVert}
\newcommand{\doi}[1]{\href{https://doi.org/#1}{doi:\,#1}}

\makeatletter
\let\originalNamedTheorem\@opargbegintheorem
\renewcommand{\@opargbegintheorem}[3]{%
  \originalNamedTheorem{#1}{#2}{#3}\leavevmode\unskip\par\nobreak}
\makeatother
\ShortHeadings{Smooth and Stable Spurious Critical Points}{Choi and Seo}
\firstpageno{1}
\title{Smooth and Stable Spurious Critical Points\\of the Sliced-Wasserstein Loss}
\author{%
  \name Beomjun Choi \email \href{mailto:bchoi@kaist.ac.kr}{bchoi@kaist.ac.kr} \\
  \addr Department of Mathematical Sciences, Korea Advanced Institute of Science and Technology
  \AND
  \name Geuntaek Seo \email \href{mailto:gtseo@postech.ac.kr}{gtseo@postech.ac.kr} \\
  \addr Department of Mathematics, Pohang University of Science and Technology
}

\begin{document}
\setlength{\abovedisplayskip}{8pt plus 2pt minus 4pt}
\setlength{\belowdisplayskip}{8pt plus 2pt minus 4pt}
\maketitle
\thispagestyle{plain}

\begin{abstract}
We construct distinct probability measures $\mu,\rho$ on $\R^2$ with smooth, nonradial densities, where $\rho$ is everywhere positive, such that $\mu$ is a spurious critical point of the squared sliced-Wasserstein loss with target $\rho$. Although mixing $\mu$ with an arbitrarily small fraction of $\rho$ strictly lowers the loss (ruling out $W_2$ local minimality), $\mu$ is nevertheless $W_2$-Lyapunov stable for every $W_2$-continuous distributional solution of the sliced-Wasserstein flow. This answers two questions of \citet[Section~7]{vauthier2025} in the negative, with stability in the second understood in this Lyapunov sense. For small $b>0$, the smooth, positive, finite-entropy mixture $(1-b)\mu+b\rho$ admits global solutions, all remaining uniformly separated from both $\mu$ and $\rho$. Neither is a weak subsequential limit as $t\to\infty$.

Our source $\mu$ has a cross-shaped hole where its density vanishes. Any law with lower loss than $\mu$ puts mass inside this hole, while the velocity points outward across a band inside the hole. Combining the loss with a weighted hole mass thus gives a Lyapunov function controlling $\SW_2(\cdot,\mu)$. Reconstructing $\rho$ from its projections with four distant bumps in $\mu$ reduces positivity of the first density variation near the hole to a sign condition on two axial projections of a potential.
\end{abstract}
\begin{keywords}\setlength{\rightskip}{0pt}
sliced-Wasserstein distance, critical points, Lyapunov stability, Radon transform
\end{keywords}

\section{Introduction}\label{sec:introduction}

The sliced-Wasserstein distance averages one-dimensional Wasserstein distances over linear projections, offering a tractable surrogate for optimal transport in generative modeling \citep{deshpande2018generative}.
Write $\cP_p(\R^d)$ for the probability measures on $\R^d$ with finite $p$th absolute moment, and for $\nu\in\cP_2(\R^d)$ and $\theta\in\mathbb S^{d-1}$ let $\nu_\theta\coloneqq(x\mapsto\theta\cdot x)_\#\nu\in\cP_2(\R)$ be the law of $\theta\cdot X$ when $X\sim\nu$.
Throughout this paper we take uniform slicing, with $\sigma$ the uniform law on $\mathbb S^{d-1}$.
For a target $\rho\in\cP_2(\R^d)$, the sliced-Wasserstein loss (half the squared sliced-Wasserstein distance) is
\begin{equation}\label{eq:loss}
 F_\rho(\nu)=\tfrac12\SW_2^2(\nu,\rho)
 =\tfrac12\int W_2^2(\nu_\theta,\rho_\theta)\dd\sigma(\theta).
\end{equation}

To minimize $F_\rho$, one considers its formal Wasserstein gradient flow on $\cP_2(\R^d)$. In each direction $\theta$, the one-dimensional optimal transport pulls mass toward $\rho_\theta$, and particles follow the angular average of these directional displacements. The loss $F_\rho(\mu)$ vanishes if and only if $\mu=\rho$, in which case every projected displacement vanishes individually. When $\mu\ne\rho$, however, these projected displacements cannot all vanish, raising two questions. First, can they nevertheless cancel in the angular average throughout $\supp\mu$, yielding a \emph{spurious} critical point (one with $F_\rho(\mu)>0$)? Second, can the flow remain trapped near such a stationary law even starting from a strictly lower loss?

Known examples of spurious critical points are singular, such as measures supported on a hyperplane \citep{vauthier2025} or a sphere \citep{diaz2026barycenters}. How regularity and stability constrain critical points remained open; in particular, \citet[Section~7]{vauthier2025} ask:

\smallskip
\noindent\begin{minipage}{\linewidth}
\textbf{Question 1.}\quad Does every absolutely continuous Wasserstein or Lagrangian critical point equal $\rho$?\par\smallskip
\noindent\textbf{Question 2.}\quad Does every stable atomless critical point equal $\rho$?
\end{minipage}

\medskip
\noindent
Mixing any spurious critical point with a small fraction $b>0$ of its target strictly lowers the loss by~\eqref{eq:mixture} at arbitrarily small $W_2$ distance, ruling out $W_2$ local minimality and yielding loss-decreasing perturbations. We therefore read stability in Question~2 dynamically, as $W_2$-Lyapunov stability for the sliced-Wasserstein flow~\eqref{eq:flow}, and answer Questions~1 and~2 in the negative. Our example uses smooth, nonradial densities in $\R^2$ with an everywhere positive target $\rho$, and every solution starting sufficiently $W_2$-close to $\mu$ stays close on its interval of existence (Theorem~\ref{thm:stable}).  Moreover, $\mu$ is a strict $W_\infty$ local minimizer of $F_\rho$ (Appendix~\ref{app:perturbations}).
For sufficiently small $b>0$, the smooth, positive, finite-entropy mixture $(1-b)\mu+b\rho$ admits global solutions. Along every solution, stability keeps the sliced distance to $\mu$ below $\tfrac12\SW_2(\mu,\rho)$ and dissipation keeps the distance to $\rho$ at most $\sqrt{1-b}\,\SW_2(\mu,\rho)$, ruling out both as weak subsequential limits of any global solution (Corollary~\ref{cor:nonconvergence}).

\subsection{The flow and the main results}\label{sec:results}

Let $(S,Z)$ be the monotone (optimal) coupling of $\nu_\theta$ and $\rho_\theta$, and write $\bar\gamma^\rho_{\nu,\theta}(s)=\E[Z\mid S=s]$. When $\nu_\theta$ is atomless, $\bar\gamma^\rho_{\nu,\theta}$ agrees $\nu_\theta$-almost everywhere with the increasing optimal transport map from $\nu_\theta$ to $\rho_\theta$ (see Section~\ref{sec:energy} for the general pointwise version). The sliced-Wasserstein flow \citep{bonnotte2013unidimensional,cozzi2025asymptotics} takes the form
\begin{equation}\label{eq:flow}
 \partial_t\nu_t+\operatorname{div}(\nu_t v^\rho_{\nu_t})=0,\qquad
 v^\rho_\nu(x)=\int
 (\bar\gamma^\rho_{\nu,\theta}(\theta\cdot x)-\theta\cdot x)\theta\dd\sigma(\theta).
\end{equation}
\begin{flowdefinition}
A \emph{solution} is a $W_2$-continuous distributional solution of \eqref{eq:flow} on $[0,\infty)$, or on a specified interval $I\subset[0,\infty)$ containing $0$. A law $\mu\in\cP_2(\R^d)$ is \emph{Wasserstein critical} if the right derivative of $F_\rho$ vanishes along each constant-speed $W_2$ geodesic from $\mu$. It is \emph{Lagrangian critical} if the same holds along $(\Id+t\xi)_\#\mu$ for every $\xi\in L^2(\mu;\R^d)$ \citep[Section~1 and Definition~4.1]{vauthier2025}.
\end{flowdefinition}
When $\mu$ is atomless, Wasserstein and Lagrangian criticality are both equivalent to $v^\rho_\mu=0$ $\mu$-almost everywhere (Proposition~\ref{prop:atomless-criticality} in Appendix~\ref{app:criticality}), termed \emph{barycentric Lagrangian criticality} in \citet[Definition~4.2]{vauthier2025}.  Question~2 therefore does not depend on which of these notions is used.

\Needspace{15\baselineskip}
\begin{theorem}[A smooth and stable spurious critical point]\label{thm:stable}
There exist distinct $\mu,\rho\in\cP_2(\R^2)$ with smooth nonradial densities comparable to $|x|^{-5}$ at infinity; the density of $\rho$ is everywhere positive, while that of $\mu$ vanishes on a nonempty open set.
\begin{enumerate}
\item \emph{Criticality.} We have $F_\rho(\mu)>0$ and $v^\rho_\mu=0$ $\mu$-almost everywhere. For some $C_0>0$ and all $\nu\in\cP_2(\R^2)$,
\begin{equation}\label{eq:quadratic}
 -C_0W_2^2(\nu,\mu)\le F_\rho(\nu)-F_\rho(\mu)
                    \le\tfrac14 W_2^2(\nu,\mu).
\end{equation}
In particular, $\mu$ is both Wasserstein and Lagrangian critical.
\item \emph{Stability.} For every $r>0$ there exists $r_{\mathrm{init}}>0$ such that every solution $(\nu_t)_{t\in I}$ with $W_2(\nu_0,\mu)<r_{\mathrm{init}}$ satisfies $W_2(\nu_t,\mu)<r$ for all $t\in I$. Moreover, for some $C,r_0>0$, every solution $(\nu_t)_{t\in I}$ with $W_2(\nu_0,\mu)<r_0$ satisfies
\begin{equation}\label{eq:uniform-sliced-stability}
 \sup_{t\in I}\SW_2(\nu_t,\mu)\le C W_2(\nu_0,\mu).
\end{equation}
\end{enumerate}
\end{theorem}

For $0<b<1$, set $\mu_b=(1-b)\mu+b\rho$. Keeping $b\rho_\theta$ fixed on each slice and coupling the rest optimally bounds the loss, while keeping $(1-b)\mu$ fixed in the plane and coupling $b\rho$ to $b\mu$ optimally scales the squared $W_2$ cost by $b$, giving
\begin{equation}\label{eq:mixture}
 F_\rho(\mu_b)\le(1-b)F_\rho(\mu),\qquad
 W_2(\mu_b,\mu)\le\sqrt b\,W_2(\rho,\mu).
\end{equation}
Section~\ref{sec:existence} shows that every $\mu_b$ admits a global solution on $[0,\infty)$, yielding the following consequence.

\Needspace{11\baselineskip}
\begin{corollary}[Separation from the target and the critical point]\label{cor:nonconvergence}
Let $\mu,\rho$ be as in Theorem~\ref{thm:stable}, and set $D\coloneqq\SW_2(\mu,\rho)=\sqrt{2F_\rho(\mu)}>0$.
\begin{enumerate}
\item \emph{Initial laws near $\mu$.} There is a $W_2$ ball around $\mu$ from which every solution $(\nu_t)_{t\in I}$ satisfies $\SW_2(\nu_t,\rho)\ge D/2$ (equivalently, $F_\rho(\nu_t)\ge F_\rho(\mu)/4$) for all $t\in I$. Moreover, no global solution starting in this ball has a subsequence converging weakly to $\rho$ as $t\to\infty$.
\item \emph{Initial laws $\mu_b$.} For every $0<b<1$, $\mu_b$ has a smooth, everywhere positive density $f_b$ with finite entropy $\int_{\R^2} f_b\log f_b\dd x$ and admits a global solution. Every solution from $\mu_b$ satisfies $\SW_2(\nu_t,\mu)\ge(1-\sqrt{1-b})D$ on its interval of existence, and no global solution converges weakly along a subsequence to $\mu$ as $t\to\infty$. For small $b>0$, $\mu_b$ also lies in the ball of part~1.
\end{enumerate}
\end{corollary}

\citet[Section~1, Question~1]{cozzi2025asymptotics} ask whether solutions of~\eqref{eq:flow} always converge weakly to the target. They prove weak convergence for a standard Gaussian target under finite entropy and second moment \citep[Theorem~4.1]{cozzi2025asymptotics}. While their counterexamples start from singular laws, they suggest that finite initial entropy might suffice in general. Corollary~\ref{cor:nonconvergence} rules this out even when $\mu_b$ and $\rho$ have smooth, everywhere positive densities and finite entropy.

\subsection{How cancellation and stability coexist}\label{sec:idea}

Why must a spurious critical point vanish on a region, and how can it nevertheless be stable? By energy dissipation~\eqref{eq:energy}, stationarity forces $v_\mu^\rho=0$ $\mu$-almost everywhere. For a critical law, however, full support $\supp\mu=\R^d$ implies $\mu=\rho$ (Proposition~\ref{prop:full-support}), so a spurious critical point must have a \emph{hole}, an open set of zero mass. In our construction, both projected laws $\mu_\theta$ and $\rho_\theta$ have strictly positive densities on $\R$. The one-dimensional monotone transports therefore extend continuously everywhere, allowing $v_\mu^\rho$ to be nonzero inside the hole while vanishing on $\supp\mu$.

\begin{figure}[htbp]
\centering
\includegraphics{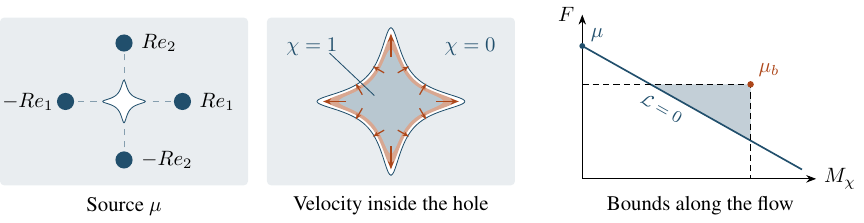}
\caption{The source, the outward velocity, and the bounds along the flow. For fixed small $b$, monotonicity of $F_\rho$ and $M_\chi$ gives the two dashed bounds $F_\rho(\mu_b)$ and $M_\chi(\mu_b)$, while $\mathcal L\ge0$ in~\eqref{eq:lyapunov} closes the shaded triangle.}
\label{fig:mechanisms}
\end{figure}

For stability, we prescribe $v_\mu^\rho=\nabla P$ with a smooth potential $P$ supported strictly inside the hole. By Section~\ref{sec:stability}, any law $\nu$ with $F_\rho(\nu)<F_\rho(\mu)$ must charge $\{P>0\}$. Let $\chi$ be a smooth cutoff equal to $1$ on $\{P>0\}$ and decreasing to $0$ across a band inside the hole where $v_\mu^\rho$ points strictly outward. This outward motion persists for nearby laws, so the weighted mass $M_\chi(\nu)=\int\chi\dd\nu$ is nonincreasing along nearby solutions alongside $F_\rho(\nu)$ (Figure~\ref{fig:mechanisms}). Thus $\mathcal L(\nu)=F_\rho(\nu)-F_\rho(\mu)+\|P\|_\infty M_\chi(\nu)$ gives a Lyapunov function controlling $\SW_2(\nu,\mu)$.

The challenge is to realize $v_\mu^\rho=\nabla P$ with an everywhere positive target density. Near the hole, it suffices to make the first variation of the reconstructed density uniformly positive. By placing four distant bumps in $\mu$, we reduce this to a sign test on two axial projections of the potential (Section~\ref{sec:construction}). A thin cross keeps at least one coordinate near zero, so a positive peak on one axis offsets any negative contribution from the other.

\paragraph{Related work.}
\citet{rabin2012wasserstein} introduced the sliced-Wasserstein distance for point clouds. Variants of its dynamics include diffusive flows \citep{liutkus2019flows} and stochastic slice matching \citep{li2026measure,thurin2026convergence} (compared with our deterministic flow in Appendix~\ref{app:updates}). On the landscape side, \citet{tanguy2025discrete} study discrete critical points and Monte Carlo approximations. Under uniformly bounded target projection densities, \citet[Proposition~5.14]{vauthier2026limits} shows that weak limits of semi-discrete local minimizers have finite $1$-Riesz energy.

\citet{brosse2026critical} highlights the role of holes and finds nontrivial solutions of the cancellation equation $v_\mu^\rho=0$ for a radial source on a planar annulus, where target positivity remains open.
In Appendix~\ref{app:geometry}, our four-bump method handles an annular hole with an everywhere positive target, though both densities are nonradial. Finally, \citet[Proposition~4]{thurin2026convergence} prove gradient domination when both densities are comparable to a common reference density satisfying a Poincar\'e inequality. That hypothesis fails here because $\rho$ assigns positive mass to an open set where $\mu$ vanishes.

\section{Comparison and stability}\label{sec:stability}

Three probability measures on the line admit a joint coupling in which all three pairs are optimal for the quadratic cost. After setting up the velocity and energy dissipation (Section~\ref{sec:energy}), we average this three-measure comparison over directions to establish full-support rigidity, control the loss via a hole potential, and build the Lyapunov function proving Theorem~\ref{thm:stable}.

\subsection{Monotone rearrangement and energy dissipation}\label{sec:energy}

Let $\alpha,\beta\in\cP_2(\R)$ have cumulative distribution functions $F,G$, and write $F^{-1}(u)=\inf\{s:F(s)>u\}$, $0<u<1$, for the right-continuous generalized inverse of $F$ (similarly for $G^{-1}$). For $U_*$ uniform on $(0,1)$, $(F^{-1}(U_*),G^{-1}(U_*))$ is an optimal coupling of $\alpha$ and $\beta$ \citep[Theorem~2.18 and~(2.52)]{villani2003topics}, so
\[
 W_2^2(\alpha,\beta)=\int_0^1 |F^{-1}(u)-G^{-1}(u)|^2\dd u.
\]
If $\alpha$ is atomless, this coupling is induced by the \emph{monotone rearrangement} $G^{-1}\circ F$ \citep[Remark~2.19(iv)]{villani2003topics}.

Write $G_{\eta,\theta}(s)=\eta_\theta((-\infty,s])$ for each projection $\eta_\theta$. The coupling in~\eqref{eq:flow} is given by $S=G_{\nu,\theta}^{-1}(U_*)$ and $Z=G_{\rho,\theta}^{-1}(U_*)$, where $G_{\nu,\theta}(S-)\le U_*\le G_{\nu,\theta}(S)$ forces $U_*=G_{\nu,\theta}(S)$ outside the atoms of $\nu_\theta$. Fixing $s$ and putting $a=G_{\nu,\theta}(s-)$ and $b=G_{\nu,\theta}(s)$, if $a<b$ then $\{S=s\}$ and $\{a<U_*<b\}$ agree up to a null set, so $U_*$ given $S=s$ is uniform on $(a,b)$. We therefore fix the pointwise representative
\[
 \bar\gamma^\rho_{\nu,\theta}(s)
 =\begin{cases}
 \displaystyle\frac{1}{b-a}\int_a^b G_{\rho,\theta}^{-1}(u)\dd u,
     & a<b,\\[4pt]
 G_{\rho,\theta}^{-1}(a), & 0<a=b<1,\\
 0, & a=b\in\{0,1\},
 \end{cases}
\]
which is jointly Borel in $(\nu,\theta,s)$ because distribution functions are half-space masses and the infima in $G_{\rho,\theta}^{-1}$ may be taken over rationals.

Abbreviate $F=F_\rho$ and $v_\eta=v_\eta^\rho$. For any coupling $(X,Y)$ of $\eta,\nu\in\cP_2(\R^d)$, we have the upper bound
\begin{equation}\label{eq:upper}
 F(\nu)-F(\eta)\le -\E[v_\eta(X)\cdot(Y-X)]+\frac1{2d}\E|Y-X|^2.
\end{equation}
Indeed, given $S=\theta\cdot X$, draw $Z$ conditionally independent of $(X,Y)$ from the conditional target law in the monotone coupling of $\eta_\theta$ and $\rho_\theta$, so that $(S,Z)$ is optimal and $(\theta\cdot Y,Z)$ is admissible. Expanding $|\theta\cdot Y-Z|^2-|S-Z|^2$, taking expectations so conditional independence replaces $Z$ in the cross term by $\bar\gamma^\rho_{\eta,\theta}(S)$, and averaging over $\theta$ via~\eqref{eq:flow} and $\int\theta\theta^{\mathsf T}\dd\sigma=I/d$ gives~\eqref{eq:upper}. This extends \citet[Proposition~4.7(b)]{vauthier2025} (whose field is $-v_\eta$) from maps $Y=X+\xi(X)$ to arbitrary couplings.

\begin{lemma}[Energy dissipation identity]\label{lem:energy}
Every solution of~\eqref{eq:flow} satisfies, for all $s\le t$ in its interval of existence,
\begin{equation}\label{eq:energy}
 F(\nu_t)+\int_s^t\norm{v_{\nu_u}}_{L^2(\nu_u)}^2\dd u=F(\nu_s).
\end{equation}
\end{lemma}

\emph{Idea of the proof.} For $X\sim\nu_t$ and $S=\theta\cdot X$, the projected curve $(\nu_t)_\theta$ solves the one-dimensional continuity equation with velocity $u_t(s)=\E[\theta\cdot v_{\nu_t}(X)\mid S=s]$.
For almost every $t$, the projected cost satisfies
$ \frac12\frac{\mathrm d}{\mathrm dt}W_2^2((\nu_t)_\theta,\rho_\theta)
 =\E\big[(S-\bar\gamma^\rho_{\nu_t,\theta}(S))u_t(S)\big].$
Since the first factor depends only on $S$, we may replace $u_t(S)$ by $\theta\cdot v_{\nu_t}(X)$ inside the expectation.
By~\eqref{eq:flow}, averaging over $\theta$ then yields the dissipation identity $\tfrac{\mathrm d}{\mathrm dt}F(\nu_t)=-\E|v_{\nu_t}(X)|^2$.
Appendix~\ref{app:energy} justifies each step.

\subsection{Comparing three measures on the line}\label{sec:rigidity}

Fix a direction $\theta$, and for $u$ uniform on $(0,1)$ set $p=G_{\mu,\theta}^{-1}(u)$, $q=G_{\nu,\theta}^{-1}(u)$, and $r=G_{\rho,\theta}^{-1}(u)$. Then $(p,r)$ and $(q,r)$ are optimal couplings with $\rho_\theta$, and sharing the same $u$ also makes $(p,q)$ optimal between $\mu_\theta$ and $\nu_\theta$. Hence
\[
 \begin{aligned}
 \tfrac12\int_0^1\big[(q-r)^2-(p-r)^2\big]\dd u
 &=\tfrac12\big[W_2^2(\nu_\theta,\rho_\theta)-W_2^2(\mu_\theta,\rho_\theta)\big],\\
 \int_0^1(q-p)^2\dd u&=W_2^2(\nu_\theta,\mu_\theta).
 \end{aligned}
\]
The second equality will control $\SW_2^2(\nu,\mu)$ in Lemma~\ref{lem:comparison}.

The difference of the two half-squared costs is $(q^2-p^2)/2-r(q-p)$. To isolate a term linear in $\nu-\mu$ after integration, we seek a lower bound of the form $\phi_\theta(q)-\phi_\theta(p)$. Since $p$ and $r$ are nondecreasing in $u$, the pairs $(p,r)$ form a monotone relation, though several values of $r$ may correspond to one $p$ at an atom of $\mu_\theta$. In each application below, we construct a convex function $\psi_\theta$ with $r\in\partial\psi_\theta(p)$ for almost every $u$, so the supporting line gives $\psi_\theta(q)-\psi_\theta(p)\ge r(q-p)$. Adding and subtracting $\psi_\theta(q)-\psi_\theta(p)$ and setting $\phi_\theta(s)=s^2/2-\psi_\theta(s)$ yields
\begin{equation}\label{eq:identity}
 \tfrac12\big[(q-r)^2-(p-r)^2\big] =\phi_\theta(q)-\phi_\theta(p)
 +\underbrace{\psi_\theta(q)-\psi_\theta(p)-r(q-p)}_{\ge 0}.
\end{equation}
Since $p\sim\mu_\theta$ and $q\sim\nu_\theta$, integrating~\eqref{eq:identity} over $u$ and averaging over $\theta$ with $\bar\phi(x)=\int\phi_\theta(\theta\cdot x)\dd\sigma(\theta)$ gives, whenever the terms are integrable,
\begin{equation}\label{eq:integrated-identity}
 F(\nu)-F(\mu)=\int\bar\phi\,\dd(\nu-\mu)
 +\int\!\!\int_0^1
 \big[\psi_\theta(q)-\psi_\theta(p)-r(q-p)\big]\dd u\dd\sigma(\theta).
\end{equation}
Below, Proposition~\ref{prop:full-support} shows $\bar\phi$ is constant and drops the nonnegative remainder, while Lemma~\ref{lem:comparison} identifies $\bar\phi$ up to a constant and bounds the remainder from both sides via $(q-p)^2$.

Recall from Section~\ref{sec:results} that $\mu$ is barycentric Lagrangian critical if $v_\mu=0$ $\mu$-almost everywhere.

\begin{proposition}[Full-support rigidity]\label{prop:full-support}
Let $d\ge1$ and $\mu,\rho\in\cP_2(\R^d)$ with $\supp\mu=\R^d$. If $\mu$ is barycentric Lagrangian critical, then $\mu=\rho$.
\end{proposition}

The full proof in Appendix~\ref{app:full-support} adapts \citet[Lemma~5.7.2]{bonnotte2013unidimensional} (restated on a common ball in \citet[Proposition~4.6]{vauthier2025}). Full support gives $G_{\mu,\theta}(s)\in(0,1)$ for all $s$. A locally uniform bound on the nondecreasing integrand $G_{\rho,\theta}^{-1}\circ G_{\mu,\theta}$ (Appendix~\ref{app:full-support}) makes
\[
 \psi_\theta(s)=\int_0^s G_{\rho,\theta}^{-1}(G_{\mu,\theta}(t))\dd t,\qquad
 V(x)=\int\psi_\theta(\theta\cdot x)\dd\sigma(\theta)
\]
finite everywhere, while monotonicity of the integrand makes them convex. Fix $s$ and put $a=G_{\mu,\theta}(s-)$, $b=G_{\mu,\theta}(s)$. Monotonicity gives $G_{\rho,\theta}^{-1}(u)\in\partial\psi_\theta(s)$ for every $u\in[a,b]$. At $s=p$, this yields $r\in\partial\psi_\theta(p)$ for~\eqref{eq:identity} since $G_{\mu,\theta}(p-)\le u\le G_{\mu,\theta}(p)$. By Section~\ref{sec:energy}, $\bar\gamma^\rho_{\mu,\theta}(s)$ equals $G_{\rho,\theta}^{-1}(a)$ when $a=b$ (as $0<a<1$) and averages $G_{\rho,\theta}^{-1}$ over $(a,b)$ when $a<b$, so $\bar\gamma^\rho_{\mu,\theta}(s)\in\partial\psi_\theta(s)$ in both cases. Averaging the supporting lines and using~\eqref{eq:flow} and $\int\theta\theta^{\mathsf T}\dd\sigma=I/d$, we obtain $x/d+v_\mu(x)\in\partial V(x)$.

Criticality gives $x/d\in\partial V(x)$ on a dense set of full $\mu$-measure, and the closed graph of $\partial V$ extends this inclusion to all $x$. The subgradient inequalities at $x$ and $x+h$ yield $0\le V(x+h)-V(x)-x\cdot h/d\le |h|^2/d$, so $\nabla V(x)=x/d$ and $\bar\phi(x)=|x|^2/(2d)-V(x)$ is constant. The first integral in~\eqref{eq:integrated-identity} therefore vanishes (see Appendix~\ref{app:full-support} for the justification of Fubini's theorem). Taking $\nu=\rho$ gives $-F(\mu)\ge0$, so $\mu=\rho$. Since Lagrangian criticality implies barycentric Lagrangian criticality even with atoms \citep[Corollary~4.8]{vauthier2025}, every spurious Lagrangian critical point has a hole.

\subsection{How a hole controls the loss}\label{sec:geometry}

When $\mu$ has a hole, $\bar\phi$ can vary inside it while $v_\mu$ still vanishes on $\supp\mu$. In $\R^2$, we realize this variation by prescribing $v_\mu^\rho=\nabla P$ for a potential $P$ supported in the hole. Section~\ref{sec:construction} proves the following proposition (primes denote differentiation in the scalar variable).

\begin{proposition}[A velocity supported in the hole]\label{prop:geometry}
There exist $\mu,\rho\in\cP_2(\R^2)$ with the density properties of Theorem~\ref{thm:stable} such that every projection of $\mu$ has a strictly positive density. The monotone rearrangements $T_\theta$ from $\mu_\theta$ to $\rho_\theta$ are smooth in $(\theta,s)$ and satisfy $0<m\le T_\theta'(s)\le L$ uniformly. There exist $P,\chi\in C_c^\infty(\R^2)$ whose supports lie strictly inside the hole, at a positive distance from $\supp\mu$, such that the pointwise velocity satisfies
\begin{equation}\label{eq:field}
 v_\mu^\rho(x)=\int (T_\theta(\theta\cdot x)-\theta\cdot x)\theta
 \,\dd\sigma(\theta)=\nabla P(x),
\end{equation}
$0\le\chi\le1$ with $\chi=1$ on $\{P>0\}$, and for some $\lambda>0$,
\begin{equation}\label{eq:band}
 v_\mu^\rho\cdot\nabla\chi\le-\lambda|\nabla\chi|
 \qquad\text{everywhere}.
\end{equation}
\end{proposition}

\begin{lemma}[Loss comparison by monotone rearrangement]\label{lem:comparison}
Under the derivative bounds $0<m\le T_\theta'\le L$ and~\eqref{eq:field} of Proposition~\ref{prop:geometry}, with $P=0$ on $\supp\mu$, every $\nu\in\cP_2(\R^2)$ satisfies
\begin{equation}\label{eq:comparison}
 \frac m2\SW_2^2(\nu,\mu)
 \ \le\ F(\nu)-F(\mu)+\int P\,\dd\nu
 \ \le\ \frac L2\SW_2^2(\nu,\mu).
\end{equation}
\end{lemma}

\begin{proof}
By Proposition~\ref{prop:geometry}, each monotone rearrangement $T_\theta$ is continuous and strictly increasing, so $G_{\rho,\theta}\circ T_\theta=G_{\mu,\theta}$ and hence $T_\theta(G_{\mu,\theta}^{-1}(u))=G_{\rho,\theta}^{-1}(u)$ for $0<u<1$. Thus $r=T_\theta(p)$ in Section~\ref{sec:rigidity}, and we may take $\psi_\theta(s)=\int_0^s T_\theta(t)\dd t$ in~\eqref{eq:identity}.

Since $\sup_\theta|T_\theta(0)|<\infty$ and $T_\theta'\le L$, we have $|\phi_\theta'(s)|=|s-T_\theta(s)|\le C(1+|s|)$, giving at most quadratic growth and justifying differentiation under the angular integral. By~\eqref{eq:field},
\[
 \nabla\bar\phi(x)=
 \int(\theta\cdot x-T_\theta(\theta\cdot x))\theta\dd\sigma(\theta)
 =-\nabla P(x),
\]
so $\bar\phi+P$ is constant; since $P=0$ on $\supp\mu$, we obtain $\int\bar\phi\,\dd(\nu-\mu)=-\int P\dd\nu$.

For the remainder, Taylor's formula with $r=\psi_\theta'(p)$ and $\psi_\theta''=T_\theta'$ gives
\[
 \psi_\theta(q)-\psi_\theta(p)-r(q-p)
 =(q-p)^2\int_0^1(1-t)T_\theta'\big(p+t(q-p)\big)\dd t,
\]
where the integral lies in $[m/2,L/2]$. Since $(p,q)$ is optimal, $(q-p)^2$ integrates over $u$ and $\theta$ to $\SW_2^2(\nu,\mu)$. Substituting the bounds on the remainder and the potential term into~\eqref{eq:integrated-identity} proves~\eqref{eq:comparison}.
\end{proof}

In particular, $F(\nu)<F(\mu)$ forces $\int P\dd\nu>0$, so $\nu$ must place positive mass on $\{P>0\}$ inside the hole, where $\chi=1$.

\subsection{A Lyapunov function from the loss and the cutoff mass}\label{sec:lyapunov}

The middle expression in~\eqref{eq:comparison} controls $\SW_2^2(\nu,\mu)$, but $\int P\dd\nu_t$ has time derivative $\int\nabla P\cdot v_{\nu_t}\dd\nu_t$. Even replacing $v_{\nu_t}$ by the reference velocity $v_\mu$ gives $\int|\nabla P|^2\dd\nu_t\ge0$, offering no monotonicity in the desired direction. Replacing $P$ by $\|P\|_\infty\chi$ shifts the derivative onto the band $\supp\nabla\chi$, where the outward velocity gives the desired sign.

\begingroup
\renewcommand{\proofname}{Proof of Theorem~\ref{thm:stable} given Proposition~\ref{prop:geometry}.}
\begin{proof}
\emph{Criticality.} Since $\rho$ charges the hole while $\mu$ vanishes there, $F(\mu)>0$. By~\eqref{eq:field}, $v_\mu=0$ on $\supp\mu$, so applying~\eqref{eq:upper} with $\eta=\mu$ and an optimal coupling yields $F(\nu)-F(\mu)\le W_2^2(\nu,\mu)/4$. For the lower bound, set $A=\|P\|_\infty$, $a=\operatorname{dist}(\supp\chi,\supp\mu)>0$, and $M_\chi(\nu)=\int\chi\dd\nu$. Transporting mass from $\supp\mu$ into $\supp\chi$ moves it by at least $a$, so $M_\chi(\nu)\le a^{-2}W_2^2(\nu,\mu)$. Since $P\le A\chi$, \eqref{eq:comparison} gives $F(\nu)-F(\mu)\ge -A M_\chi(\nu)$, proving~\eqref{eq:quadratic} with $C_0=A/a^2$. Because both perturbation curves in the definition of criticality travel $O(t)$ in $W_2$, the right derivative of $F$ vanishes along each.

\emph{Stability.} Retaining the sliced-distance term in~\eqref{eq:comparison} gives
\begin{equation}\label{eq:lyapunov}
 \tfrac m2\SW_2^2(\nu,\mu)
 \le\mathcal L(\nu)\coloneqq F(\nu)-F(\mu)+A M_\chi(\nu)
 \le(\tfrac14+A/a^2)W_2^2(\nu,\mu).
\end{equation}
The loss is nonincreasing by~\eqref{eq:energy}. To see that $M_\chi$ is also nonincreasing near $\mu$, suppose $\nu_j\Rightarrow\mu$, $\theta_j\to\theta$, and $s_j\to s$. Then $(\nu_j)_{\theta_j}\Rightarrow\mu_\theta$, and because $\mu_\theta$ has a strictly positive density, both $G_{\nu_j,\theta_j}(s_j-)$ and $G_{\nu_j,\theta_j}(s_j)$ converge to $G_{\mu,\theta}(s)\in(0,1)$. Joint continuity of $G_{\rho,\theta}^{-1}(u)$ in $(\theta,u)$ yields $\bar\gamma^\rho_{\nu_j,\theta_j}(s_j)\to T_\theta(s)$ even at atoms, and compactness upgrades this to uniform convergence over $\theta$ and bounded $s$ (Appendix~\ref{app:local}). Averaging in~\eqref{eq:flow} gives $r_*>0$ such that $\sup_{\supp\nabla\chi}|v_\nu-v_\mu|\le\lambda/2$ whenever $W_2(\nu,\mu)<r_*$. Inside this ball, \eqref{eq:band} gives $v_\nu\cdot\nabla\chi\le-(\lambda/2)|\nabla\chi|$. Testing~\eqref{eq:flow} with $\chi$ shows that $M_\chi(\nu_t)$ is absolutely continuous and satisfies, for almost every $t\in I$ prior to exit,
\[
 \frac{d}{dt}M_\chi(\nu_t)=\int v_{\nu_t}\cdot\nabla\chi\dd\nu_t
 \le -\frac{\lambda}{2}\int|\nabla\chi|\dd\nu_t\le0.
\]
Hence $\mathcal L(\nu_t)\le\mathcal L(\nu_0)$ up to the first exit, and applying~\eqref{eq:lyapunov} at times $t$ and $0$ yields
\[
 \SW_2(\nu_t,\mu)\le C W_2(\nu_0,\mu),\qquad
 C=\sqrt{\tfrac2m(\tfrac14+A/a^2)}.
\]

\emph{Excluding an exit.} Given $r>0$, put $s=\min(r,r_*/2)$. Since convergence to $\mu$ in $\SW_2$ implies weak convergence and convergence of second moments, hence convergence in $W_2$ (Appendix~\ref{app:local}), we have
\[
 c_s\coloneqq\inf_{W_2(\nu,\mu)\ge s}\SW_2(\nu,\mu)>0.
\]
Take $r_{\mathrm{init}}\coloneqq\min(s,c_s/C)$ and any solution $(\nu_t)_{t\in I}$ with $W_2(\nu_0,\mu)<r_{\mathrm{init}}$. If the trajectory first reached $W_2$ distance $s$ at some $\tau\in I$, then $s<r_*$ would make the sliced bound hold through $\tau$, giving the contradiction $c_s\le\SW_2(\nu_\tau,\mu)\le C W_2(\nu_0,\mu)<c_s$. Continuity therefore keeps $W_2(\nu_t,\mu)<s\le r$ for all $t\in I$, and taking $r=r_*/2$, $r_0=r_{\mathrm{init}}$ yields~\eqref{eq:uniform-sliced-stability}.
\end{proof}
\endgroup

The proof also highlights a distinction between two ways of making a perturbation small in $W_2$, namely moving every particle a short distance or moving a small amount of mass a long distance.
Because $\supp P$ lies at a positive distance from $\supp\mu$, uniformly small displacements cannot reach $\supp P$ and hence cannot lower the loss by~\eqref{eq:comparison}. In particular, the symmetric split translation of \citet[Proposition~5.2]{vauthier2025} ($x\mapsto x\pm te$ with equal probability) increases the loss for small $t\ne0$ (Appendix~\ref{app:perturbations}). By contrast, the mixtures~\eqref{eq:mixture} lower it by moving a small amount of mass across the gap at low $W_2$ cost.

\section{A fixed hole and four distant bumps}\label{sec:construction}

To prove Proposition~\ref{prop:geometry}, we work backwards from~\eqref{eq:field}. Fixing a smooth potential $U$ inside a hole of $\mu$, we construct increasing slice maps whose displacements average to $\nabla P$ with $P=cU$ ($c>0$), vanishing automatically on $\supp\mu$. Two questions govern whether these transported slices come from a valid target $\rho$: do they arise from a single planar signed density, and is that density positive even inside the hole? The first leads us to match second moments across directions (Sections~\ref{sec:slices} and~\ref{sec:reconstruct}); the second dictates the four distant bumps and thin cross (Sections~\ref{sec:positive} and~\ref{sec:profiles}). Once $U$ and the hole are fixed, we place the four bumps at a large distance $R$ from the origin and then choose a small perturbation size $\varepsilon>0$.

\subsection{Prescribing the projections}\label{sec:slices}

Let us call a function \emph{square-invariant} if coordinate reflections and interchange leave it unchanged. Fix a nonzero square-invariant $U\in C_c^\infty(\R^2)$ and a square-invariant cutoff $\zeta\in C_c^\infty(\R^2)$ with $0\le\zeta\le1$ and $\zeta=1$ near $\supp U$; multiplying the background by $1-\zeta$ creates the hole.

Place four identical bumps at radius $R$ on the axes (Figure~\ref{fig:mechanisms}, left), using a smooth radial probability density $b_0$ supported in the unit ball with $b_0(0)>0$. With $\mathcal E=\{\pm e_1,\pm e_2\}$ and $\br{x}=(1+|x|^2)^{1/2}$, set
\begin{equation}\label{eq:source}
 f_R(x)=\frac{1}{Z_R}\left[\sum_{e\in\mathcal E}b_0(x-Re)
     +R^{-2}(1-\zeta(x))\br{x}^{-5}\right],\qquad \mu=f_R\dd x,
\end{equation}
where $Z_R=4+O(R^{-2})$ normalizes the mass. For large $R$, the bumps miss $\supp\zeta$ so $f_R$ vanishes near $\supp U$. The $|x|^{-5}$ tail absorbs perturbations at infinity and gives $\mu$ a finite second moment but an infinite third absolute moment, avoiding higher moment constraints on the slices.

Write $\Rad f(\theta,s)$ for the line integral of $f$ along $\theta\cdot x=s$. Every line meets the positive tail, so $g_\theta(s)=\Rad f_R(\theta,s)>0$. Because $b_0$ is radial, $B(s)=\Rad b_0(\theta,s)$ is independent of $\theta$ and defines a smooth probability density supported in $[-1,1]$. From~\eqref{eq:source},
\begin{equation}\label{eq:projected}
 Z_R g_\theta(s)=\sum_{e\in\mathcal E}B(s-R\theta\cdot e)+R^{-2}J_\theta(s),
\end{equation}
where $J_\theta(s)=\Rad[(1-\zeta)\br{\cdot}^{-5}](\theta,s)=\tfrac43(1+s^2)^{-2}-\Rad[\zeta\br{\cdot}^{-5}](\theta,s)$, whose last term is smooth and compactly supported in $s$ uniformly in $\theta$.

If the transported slices come from a square-invariant law $\rho$ with $X\sim\rho$, symmetry forces $\E[X_1X_2]=0$ and $\E X_1^2=\E X_2^2$, so $\E[(\theta\cdot X)^2]=\tfrac12\E|X|^2$ is independent of $\theta$ (though possibly different from that of $\mu$).

\begin{lemma}[Construction of compatible slice maps]\label{lem:slice-maps}
Fix $\mu$ in~\eqref{eq:source} with $R$ large. There exist odd increasing diffeomorphisms $T_{\varepsilon,\theta}$ of $\R$, jointly smooth in $(\varepsilon,\theta,s)$ for small $|\varepsilon|$, square-invariant in $\theta$, with $T_{0,\theta}=\Id$, and $V_\varepsilon>0$, $c_\varepsilon$ ($c_\varepsilon>0$ for $\varepsilon>0$) such that
\[
 \begin{aligned}
 &\text{(i) Slope bounds} &&\tfrac12\le T'_{\varepsilon,\theta}(s)\le\tfrac32,\\
 &\text{(ii) Common second moment} &&\int_\R T_{\varepsilon,\theta}(s)^2\dd\mu_\theta(s)=V_\varepsilon,\\
 &\text{(iii) Prescribed velocity} &&\int(T_{\varepsilon,\theta}(\theta\cdot x)-\theta\cdot x)\theta\dd\sigma
 =c_\varepsilon\nabla U(x).
 \end{aligned}
\]
\end{lemma}

\begin{proof}
\emph{Prescribing the velocity.} To produce a multiple of $\nabla U$ in~\eqref{eq:field}, we write $U$ as an angular average of functions of $\theta\cdot x$ and differentiate. With $\widehat f(\xi)=\int e^{i\xi\cdot x}f(x)\dd x$ and $\widehat{|D_s|h}(r)=|r|\widehat h(r)$, polar Fourier inversion and $\widehat{\Rad U}(\theta,r)=\widehat U(r\theta)$ yield
\begin{equation}\label{eq:radon}
 U(x)=\tfrac12\int(|D_s|\Rad U)(\theta,\theta\cdot x)\dd\sigma(\theta),
\end{equation}
where the factor $1/2$ corrects for counting each nonzero frequency twice as $r\theta$.
Differentiating yields
\begin{equation}\label{eq:cancel}
 H_\theta=\tfrac12\partial_s|D_s|\Rad U(\theta,\cdot),\qquad
 \int H_\theta(\theta\cdot x)\theta\dd\sigma=\nabla U(x).
\end{equation}
By symmetry, $H_\theta$ is odd in $s$ and square-invariant in $\theta$, and with angular derivative $\partial_\theta$ satisfies
\begin{equation}\label{eq:H}
 |\partial_\theta^k\partial_s^j H_\theta(s)|
 \le C_{k,j}\br{s}^{-3-j}\qquad(j,k\ge0).
\end{equation}
Indeed, the $s$-Fourier transform of $\partial_\theta^k\partial_s^j H_\theta$ is $\tfrac12(-ir)^{j+1}|r|\,\partial_\theta^k\widehat U(r\theta)$, which vanishes to order at least $j+2$ at zero and decays rapidly at infinity. Integrating by parts $j+3$ times on each half-line gives~\eqref{eq:H}, since only the final step can yield a boundary term at zero.

\emph{Matching the moments.}
By~\eqref{eq:cancel}, $s\mapsto s+\varepsilon H_\theta(s)$ gives average displacement $\varepsilon\nabla U$, but the transported second moments need not agree across directions. For $S\sim\mu_\theta$, symmetry and~\eqref{eq:source} give $V_0=\E S^2=\tfrac12\int|x|^2\dd\mu=R^2/2+O(1)$. We seek $a_\theta$ so that $a_\theta S+\varepsilon H_\theta(S)$ retains this second moment. Projecting $H_\theta(S)$ onto $S$ in $L^2$, set
\[
 m_\theta=\E[S H_\theta(S)],\qquad
 H_\theta^\perp=H_\theta(S)-m_\theta S/V_0,\qquad
 r_\theta=\E[(H_\theta^\perp)^2].
\]
Since $\E[S H_\theta^\perp]=0$, the decomposition $a_\theta S+\varepsilon H_\theta(S)=(a_\theta+\varepsilon m_\theta/V_0)S+\varepsilon H_\theta^\perp$ is orthogonal, so retaining $V_0$ requires
\[
 \E[(a_\theta S+\varepsilon H_\theta(S))^2]
 =V_0(a_\theta+\varepsilon m_\theta/V_0)^2+\varepsilon^2 r_\theta=V_0.
\]
At fixed $R$, $m_\theta$ and $r_\theta$ are bounded uniformly in $\theta$ by~\eqref{eq:H}, so the positive root $a_\theta+\varepsilon m_\theta/V_0=\sqrt{1-\varepsilon^2 r_\theta/V_0}$ is well defined for small $|\varepsilon|$ and satisfies $a_\theta\to1$ uniformly as $\varepsilon\to0$.

\emph{Canceling the drift.} Rescaling by $a_\theta$ adds a linear drift, which we cancel by dividing all maps by a constant $d_0>0$ while preserving moment equality. Write $\av a=\int a_\theta\dd\sigma$. Square-invariance of $g_\theta$ and $H_\theta$ transfers to $a_\theta$, so $\int a_\theta\theta\theta^{\mathsf T}\dd\sigma$ is scalar with trace $\av a$, hence equals $(\av a/2)I$, and~\eqref{eq:cancel} gives
\[
 \int\left(\frac{a_\theta\,\theta\cdot x+
 \varepsilon H_\theta(\theta\cdot x)}{d_0}-\theta\cdot x\right)
 \theta\dd\sigma
 =\frac{\av a-d_0}{2d_0}\,x+\frac{\varepsilon}{d_0}\nabla U(x).
\]
Since $a_\theta\to1$ uniformly, $\av a>0$ for small $|\varepsilon|$, and $d_0=\av a$ eliminates the linear drift on $\R^2$. We therefore set
\begin{equation}\label{eq:maps}
 a_\theta=\sqrt{1-\varepsilon^2r_\theta/V_0}-\varepsilon m_\theta/V_0,
 \qquad T_{\varepsilon,\theta}(s)
 =\frac{a_\theta s+\varepsilon H_\theta(s)}{\av a}.
\end{equation}
By~\eqref{eq:projected} and~\eqref{eq:H}, the coefficients are smooth. At fixed $R$, $T'_{\varepsilon,\theta}=(a_\theta+\varepsilon H_\theta')/\av a\to1$ uniformly as $\varepsilon\to0$, so for small $|\varepsilon|$ the odd maps are increasing diffeomorphisms satisfying~(i). Dividing by $\av a$ gives~(ii) with $V_\varepsilon=V_0/\av a^2$ and~(iii) with $c_\varepsilon=\varepsilon/\av a$.
\end{proof}

\subsection{Recovering the planar density}\label{sec:reconstruct}

Set $q_{\varepsilon,\theta}\dd s=(T_{\varepsilon,\theta})_\#(g_\theta\dd s)$. By the Fourier slice identity, any common planar density must have transform $\Psi_\varepsilon(r\theta)=\widehat q_{\varepsilon,\theta}(r)$. Evenness kills the linear term, while the common second moment gives a single quadratic polynomial at the origin: under~\eqref{eq:q}, $\Psi_\varepsilon(\xi)=1-V_\varepsilon|\xi|^2/2+O(|\xi|^3)$.

\begin{lemma}[Weighted Fourier inversion]\label{lem:inversion}
Let $q_{\varepsilon,\theta}(s)$ be a smooth family of even probability densities on $\R$, unchanged under $\theta\mapsto-\theta$, with common second moment $V_\varepsilon$. Suppose that, uniformly for small $|\varepsilon|$,
\begin{equation}\label{eq:q}
 |\partial_{\theta,\varepsilon}^\alpha\partial_s^j q_{\varepsilon,\theta}(s)|
 \le C_{\alpha,j}\br{s}^{-4-j}
 \quad\text{for all }\alpha,j.
\end{equation}
Then $q_{\varepsilon,\theta}$ are the projections of a real smooth signed density $f_\varepsilon$ of mass $1$ with $|\partial_\varepsilon^k f_\varepsilon(x)|\le C_k\br{x}^{-5}$ ($0\le k\le2$).
\end{lemma}

Subtracting the common quadratic leaves the integral of $\cos(rs)-1+(rs)^2/2$ against $q_{\varepsilon,\theta}$. Splitting at $|s|=1/r$ gives $O(r^3)$ for $r\le1$. This bound survives rescaled differentiation since $r\partial_r$ transfers to $q\mapsto-\partial_s(sq)$, preserving~\eqref{eq:q}. On each dyadic annulus $|\xi|\asymp t\le1$, the area factor $t^2$ and six integrations by parts after rescaling bound the inverse transform by $Ct^5(1+t|x|)^{-6}$. Summing gives $O(|x|^{-5})$. Appendix~\ref{app:inversion} gives the proof and checks~\eqref{eq:q}.

Oddness and square symmetry of $T_{\varepsilon,\theta}$ make $q_{\varepsilon,\theta}$ even with $q_{\varepsilon,-\theta}=q_{\varepsilon,\theta}$, and Lemma~\ref{lem:slice-maps}(ii) gives the common second moment $V_\varepsilon$. Lemma~\ref{lem:inversion} thus yields a smooth signed density $f_{R,\varepsilon}$, and since $T_{0,\theta}=\Id$, uniqueness of projections gives $f_{R,0}=f_R$. Writing $\eta_R=\partial_\varepsilon f_{R,\varepsilon}|_0$, Taylor's formula gives
\begin{equation}\label{eq:expansion}
 f_{R,\varepsilon}=f_R+\varepsilon\eta_R+
 O_R(\varepsilon^2\br{x}^{-5}),\qquad
 |\eta_R(x)|\le C_R\br{x}^{-5}.
\end{equation}

\subsection{What makes the density positive in the hole?}\label{sec:positive}

Fix a bounded open set $\Omega\supset\supp\zeta$. Outside $\Omega$, $f_R\ge R^{-2}\br{x}^{-5}/Z_R$ and~\eqref{eq:expansion} ensure $f_{R,\varepsilon}/f_R=1+O_R(|\varepsilon|)$ uniformly, so positivity is automatic for small $\varepsilon$. On $\overline\Omega$, which covers both the hole and the transition region $0<\zeta<1$ where $f_R$ can be arbitrarily small, we seek $\eta_R>0$.

In~\eqref{eq:projected}, $B(s-R\theta\cdot e)\ne0$ requires $|\theta\cdot e|\le(|s|+1)/R$; for bounded $s$, the bumps at $\pm Re_1$ thus select directions near $\pm e_2$ and vice versa. Define
\begin{equation}\label{eq:axial}
 \mathcal A U(y)\coloneqq\partial_s^4\Rad U(e_1,y_1)+\partial_s^4\Rad U(e_2,y_2).
\end{equation}

\begin{lemma}[The axial limit]\label{lem:axial}
For fixed $U,\zeta,b_0,\Omega$ and all sufficiently large $R$,
\begin{equation}\label{eq:axial-rate}
 \sup_{y\in\overline\Omega}
 \left|R\eta_R(y)-\frac{1}{8\pi}\mathcal A U(y)\right|\le \frac{C}{R}.
\end{equation}
\end{lemma}

\emph{Proof sketch (full proof in Appendix~\ref{app:bumps}).} Dots denote $\varepsilon$-derivatives at $0$. Since $\nabla U=0$ on $\supp\mu$, \eqref{eq:cancel} gives $\av m=\int m_\theta\dd\sigma=\int x\cdot\nabla U\dd\mu=0$, so~\eqref{eq:maps} yields $\dot{\av a}=-\av m/V_0=0$ and $\dot T_\theta(s)=H_\theta(s)-m_\theta s/V_0$. Differentiating the pushforward gives $\Rad\eta_R=-\partial_s(g_\theta\dot T_\theta)$, and applying~\eqref{eq:radon} with $\D=|D_s|\partial_s$ yields
\[
 \eta_R(y)=-\tfrac12\int
 \D\big[g_\theta(H_\theta-m_\theta s/V_0)\big](\theta\cdot y)\dd\sigma(\theta).
\]
The background and the linear correction $-m_\theta s/V_0$ contribute $O(R^{-1})$ to $R\eta_R$ (using $\int|m_\theta|\dd\sigma=O(R^{-1})$ for the latter). For the bump at $Re$, setting $t=R\theta\cdot e$ gives integrand $-\D[B(\cdot-t)H_\theta](\theta\cdot y)/(2Z_R)$, decaying as $O(\br t^{-3})$ by~\eqref{eq:H} despite the nonlocality of $\D$.
Fixing a unit normal $e^\perp$ to $e$ gives two branches for $|t|<R$,
\[
 \theta_\pm(t)=(t/R)e\pm\sqrt{1-(t/R)^2}\,e^\perp,\qquad
 R\dd\sigma=\frac{\dd t}{2\pi\sqrt{1-(t/R)^2}}.
\]
At fixed $t$, $\theta_\pm(t)\to\pm e^\perp$ and $R\dd\sigma\to\dd t/(2\pi)$, while integrating in $t$ removes $B$ since $\int B(s-t)\dd t=1$. By~\eqref{eq:cancel}, $\D H_\theta=\tfrac12\D^2\Rad U=-\tfrac12\partial_s^4\Rad U$. Two bumps with two normals each yield four equal terms per axis; with $Z_R\to4$, the prefactor is $(-\tfrac12)\cdot\tfrac14\cdot\tfrac4{2\pi}\cdot(-\tfrac12)=\tfrac1{8\pi}$.

\subsection{Why a cross works}\label{sec:profiles}

By Lemma~\ref{lem:axial}, it suffices to make $\mathcal AU>0$ on $\overline\Omega$, where symmetry gives $\mathcal AU(y)=h(y_1)+h(y_2)$ with $h(s)\coloneqq\partial_s^4\Rad U(e_1,s)$. The unit disk fails this test: if $\supp U$ lies inside the unit disk, evenness and compact support force $\int_0^1\mathcal AU(s,1-s)\dd s=2\int_0^1 h(s)\dd s=0$ along a chord. However, if $h(0)>-\min h$, keeping one coordinate near zero keeps the sum positive, pointing directly to a thin cross.

Set $\Phi(y)=|y|^2+M y_1^2y_2^2$ and $\Omega=\{\Phi<2\}$, narrowing around the axes as $M$ grows. Take $\zeta$ smooth in $\Phi$, equal to $1$ on $\Phi\le1$, $0$ on $\Phi\ge3/2$, and strictly decreasing in between, so $\supp\zeta\subset\Omega$ cuts out the hole $\{\Phi<1\}$.

\Needspace{5\baselineskip}
\begin{lemma}[A potential and cutoff for the cross]\label{lem:cross}
For all sufficiently large $M$, there exist $c_\chi>0$ and square-invariant $U,\chi\in C_c^\infty(\R^2)$ supported in $\{\Phi\le7/8\}$ such that
\[
 \min_{\overline\Omega}\mathcal AU>0,\qquad
 0\le\chi\le1,\qquad
 \chi=1\ \text{on }\{U>0\},\qquad
 \nabla U\cdot\nabla\chi\le-c_\chi|\nabla\chi|.
\]
\end{lemma}

\begin{proof}
For a nonzero real $p\in C_c^\infty((-1/8,1/8))$, form the autocorrelations of $p'$ and $p'''$,
\[
 \varphi(s)=\int p'(t)p'(t-s)\dd t,\qquad
 h_0(s)=\varphi^{(4)}(s)=\int p'''(t)p'''(t-s)\dd t.
\]
Then $\int\varphi=(\int p')^2=0$, and $h_0(0)+h_0(s)=\tfrac12\|p'''+p'''(\cdot-s)\|_2^2>0$ because $p'''$ cannot equal the negative of a translate of itself (Appendix~\ref{app:cross}), giving $h_0(0)>-\min h_0$. Since every $y\in\overline\Omega$ satisfies $\min_i|y_i|\le(2/M)^{1/4}$, continuity yields $h_0(y_1)+h_0(y_2)>0$ on $\overline\Omega$ for large $M$.

For a sufficiently narrow even probability bump $j$, $U_0(y)=\varphi(y_1)j(y_2)+j(y_1)\varphi(y_2)$ fits in $\{\Phi<1/4\}$, is square-invariant, and has axial projections $\varphi$ since $\int\varphi=0$, so $\mathcal AU_0>0$ on $\overline\Omega$.

Take smooth cutoffs $\vartheta,\omega$ falling from $1$ to $0$ on $(1/4,7/8)$ and $(1/2,3/4)$ with $\vartheta',\omega'<0$. Since $U_0$ vanishes on $1/2\le\Phi\le3/4$, we add an outward drift across the level sets of $\chi$ by setting
\begin{equation}\label{eq:profiles}
 U=U_0-\kappa\vartheta(\Phi),\qquad
 \chi=\omega(\Phi).
\end{equation}
For small $\kappa>0$, the strict axial sign persists and $\chi=1$ on $\{U>0\}\subset\supp U_0$. On $1/2\le\Phi\le3/4$, $U_0$ vanishes while $-\vartheta'(\Phi)$ and $|\nabla\Phi|$ are bounded away from zero, giving
\begin{equation}\label{eq:unitband}
 \nabla U\cdot\nabla\chi
 =-\kappa|\vartheta'(\Phi)|\,|\nabla\Phi|\,|\nabla\chi|
 \le-c_\chi|\nabla\chi|,
\end{equation}
and $\nabla\chi=0$ off the band.
\end{proof}

Appendix~\ref{app:geometry} extends this construction to annuli and rules out the axial sign for convex square-invariant holes; at $\kappa=0$, criticality persists but~\eqref{eq:band} fails for this $\chi$ (Appendix~\ref{app:updates}).

\begingroup
\renewcommand{\proofname}{Proof of Proposition~\ref{prop:geometry}.}
\begin{proof}
Fix $M$ large and take $U,\chi$ from Lemma~\ref{lem:cross}. Since $\supp U\subset\{\Phi\le7/8\}$, we have $\zeta=1$ near $\supp U$ as required in Section~\ref{sec:slices}. Because $\min_{\overline\Omega}\mathcal AU>0$, Lemma~\ref{lem:axial} lets us fix $R$ with $\min_{\overline\Omega}\eta_R>0$. For small $\varepsilon>0$, \eqref{eq:expansion} gives $f_{R,\varepsilon}\ge\varepsilon\min_{\overline\Omega}\eta_R/2>0$ on $\overline\Omega$, while Section~\ref{sec:positive} preserves positivity and the $|x|^{-5}$ tail outside $\Omega$. By Lemma~\ref{lem:inversion}, $\rho=f_{R,\varepsilon}\dd x$ has mass $1$. Both laws inherit square symmetry from their projections, hence are centered, and are nonradial since $f_R(Re_1)\ne f_R(R(e_1+e_2)/\sqrt2)$ persists for small $\varepsilon$.

By Lemma~\ref{lem:slice-maps}, \eqref{eq:maps} yields smooth monotone transports from $\mu_\theta$ to $\rho_\theta$ with slopes in $[1/2,3/2]$ and~\eqref{eq:field} with $P=c_\varepsilon U$. By~\eqref{eq:source} and strict radial increase of $\Phi$, $\supp\mu=\{\Phi\ge1\}$ while $\supp P\cup\supp\chi\subset\{\Phi\le7/8\}$, and Lemma~\ref{lem:cross} gives $\chi=1$ on $\{P>0\}$ and~\eqref{eq:band} with $\lambda=c_\varepsilon c_\chi$.
\end{proof}
\endgroup

This completes the proof of Theorem~\ref{thm:stable}; Appendix~\ref{sec:scale} computes $V_\varepsilon-V_0=2F_\rho(\mu)\asymp\varepsilon^2/R$.

\section{Global solutions and separation}\label{sec:existence}

\begin{proposition}\label{prop:existence}
For the target $\rho$ of Proposition~\ref{prop:geometry}, every absolutely continuous initial law $\nu_0$ with a finite $p$th moment for some $p>2$ admits a global solution $(\nu_t)_{t\ge0}$ of~\eqref{eq:flow} with $\nu_t\ll\mathrm{d}x$ for all $t\ge0$.
\end{proposition}

Existence by minimizing movements is proved in \citet[Theorem~2.5 and Remark~2.6]{cozzi2026convexity}, where slice maps match the conditional means in~\eqref{eq:flow} for absolutely continuous laws. In our Euler proof (Appendix~\ref{app:existence}), monotonicity of the slice maps gives $|E_h(x)-E_h(y)|\ge(1-h/2)|x-y|$ for $E_h=\Id+h v_\eta$, $0<h\le1$, on a set of full $\eta$-measure. Thus the inverse after $k$ steps is $e^T$-Lipschitz for $kh\le T$, preventing concentration in the limit.

\begingroup
\renewcommand{\proofname}{Proof of Corollary~\ref{cor:nonconvergence}.}
\begin{proof}
\emph{Separation from the target.} Set $D=\SW_2(\mu,\rho)>0$. For any solution $(\nu_t)_{t\in I}$ with $W_2(\nu_0,\mu)<\min\{r_0,D/(2C)\}$, \eqref{eq:uniform-sliced-stability} gives $\SW_2(\nu_t,\mu)<D/2$ and thus $\SW_2(\nu_t,\rho)\ge D/2$ on $I$ by the triangle inequality. To exclude a weak limit at $\rho$, use the \emph{upper} bound on $\SW_2(\nu_t,\mu)$. If $I=[0,\infty)$ and $\nu_{t_j}\Rightarrow\rho$, lower semicontinuity gives
\[
 D=\SW_2(\rho,\mu)\le\liminf_j\SW_2(\nu_{t_j},\mu)\le D/2.
\]

\emph{Separation from the critical point.} For $0<b<1$, $\mu_b$ has a smooth, everywhere positive density with $|x|^{-5}$ tails, hence finite entropy and finite $p$th moment for $2<p<3$, so Proposition~\ref{prop:existence} gives a global solution. Along any solution from $\mu_b$, \eqref{eq:energy} and~\eqref{eq:mixture} yield
\[
 \SW_2(\nu_t,\rho)\le \SW_2(\mu_b,\rho)\le\sqrt{1-b}\,D,
\]
so the triangle inequality gives $\SW_2(\nu_t,\mu)\ge(1-\sqrt{1-b})D$ throughout its interval of existence. Here the \emph{upper} bound on $\SW_2(\nu_t,\rho)$ excludes $\mu$ as a weak limit of a global solution, since $\nu_{t_j}\Rightarrow\mu$ and lower semicontinuity give $D=\SW_2(\mu,\rho)\le\liminf_j\SW_2(\nu_{t_j},\rho)\le\sqrt{1-b}\,D$. Finally, \eqref{eq:mixture} places $\mu_b$ in the ball of part~1 for small $b>0$.
\end{proof}
\endgroup

\section{Scope and limitations}\label{sec:scope}

The existence of smooth spurious critical points depends on the loss. For the squared maximum mean discrepancy with energy kernel $K(z)=-|z|^q$ ($0<q<2$) and $\mu,\rho\in\cP_q(\R^2)$ with $\mu$ absolutely continuous, $\nabla K*(\mu-\rho)=0$ $\mu$-almost everywhere already implies $\mu=\rho$ \citep[Theorem~1.4(i)(a)]{rosenzweig2026}.

For the sliced-Wasserstein flow, the constant curve at $\mu$ solves \eqref{eq:flow} since $v_\mu=0$ $\mu$-almost everywhere, and \eqref{eq:uniform-sliced-stability} shows that it is the unique solution from $\mu$. Yet Corollary~\ref{cor:nonconvergence} shows that $\mu$ attracts no neighborhood. For initial laws $\mu_b$, we do not determine whether the solution is unique or whether every solution has a weak limit as $t\to\infty$. Appendix~\ref{app:updates} compares exact and sampled updates.

Two structural limitations suggest further open problems.
In dimension $d\ge3$, a distant bump selects an equator of normals rather than two normals, so Lemma~\ref{lem:axial} no longer applies.
Moreover, finite higher moments impose further constraints: a finite absolute moment of integer order $k$ forces $\int s^k\dd\rho_\theta(s)=\int(\theta\cdot x)^k\dd\rho(x)$ to be a homogeneous polynomial in $\theta$ restricted to the sphere. Our $|x|^{-5}$ tail keeps only constraints up to order two; whether the example extends to $d\ge3$ or all finite moments is open.

\clearpage
{\small
\setlength{\bibsep}{4pt plus 1pt minus 1pt}
\pdfbookmark[1]{References}{references}
\bibliography{references}}

\pdfbookmark[1]{AI usage}{ai-usage}
\section*{AI usage}
We used large language models (primarily GPT-6 and Claude Opus 5.6) to explore candidate constructions, to develop and check mathematical arguments, and to revise the exposition and writing. We have verified all arguments and take full responsibility for the content.

\clearpage
\appendix

\section{Dissipation and the two local estimates for stability}\label{app:flow}
\subsection{Dissipation for arbitrary solutions}\label{app:energy}

\begingroup
\renewcommand{\proofname}{Proof of Lemma~\ref{lem:energy}.}
\begin{proof}
We differentiate the cost in each direction before taking the angular average. Write $v_t=v_{\nu_t}$. Jensen's inequality in \eqref{eq:flow} gives $\norm{v_t}_{L^2(\nu_t)}^2\le 2F(\nu_t)$, uniformly bounded on compact time intervals by $W_2$ continuity. Set $v_t=0$ on the $\nu_t$-null set where the angular integral fails to converge absolutely.

Fix $\theta$ and let $X\sim\nu_t$, $S=\theta\cdot X$. A test function of $(t,S)$ sees only the mean longitudinal velocity among particles with the same projection. Indeed, setting $u_t(s)=\E[\theta\cdot v_t(X)\mid S=s]$ gives
\[
 \E[\partial_s f(t,S)\,\theta\cdot v_t(X)]
 =\E[\partial_s f(t,S)\,u_t(S)] .
\]
Test \eqref{eq:flow} with $f(t,\theta\cdot x)$ times a spatial cutoff of radius $R$ and gradient bounded by $C/R$. The cutoff error tends to zero by the local-in-time velocity bound. Thus $\nu_{t,\theta}=(\nu_t)_\theta$ solves the one-dimensional continuity equation with velocity $u_t$, and $\norm{u_t}_{L^2(\nu_{t,\theta})}\le\norm{v_t}_{L^2(\nu_t)}$. Disintegrating $\dd t\,\nu_t(\dd x)$ over $(t,\theta\cdot x)$ gives a Borel version of $u_t$. The velocity bound gives absolute continuity of the projected curve in $W_2$ by \citet[Theorem~8.3.1]{ambrosio2008gradient}. On the line, $u_t$ agrees with the tangent velocity. Indeed, for almost every $t$ the difference $w_t$ of the two velocities satisfies $\partial_s(w_t\nu_{t,\theta})=0$. The finite signed measure $w_t\nu_{t,\theta}$ must then be a constant multiple of Lebesgue measure, hence zero.

Let $(S,Z)$ have the monotone coupling of $\nu_{t,\theta}$ and $\rho_\theta$ from Section~\ref{sec:energy}. By \citet[Theorem~8.4.7 and Remark~8.4.8]{ambrosio2008gradient}, for almost every $t$,
\[
 \begin{aligned}
 \frac12\frac{\mathrm d}{\mathrm dt}W_2^2(\nu_{t,\theta},\rho_\theta)
 &=\E[(S-Z)u_t(S)]\\
 &=\E[(S-\bar\gamma^\rho_{\nu_t,\theta}(S))u_t(S)]\\
 &=\E[(S-\bar\gamma^\rho_{\nu_t,\theta}(S))\,\theta\cdot v_t(X)].
 \end{aligned}
\]
The second line conditions $Z$ on $S$, which also covers atoms. The third uses the definition of $u_t$ with $S=\theta\cdot X$. The last integrand has $L^1$ norm at most $W_2(\nu_t,\rho)\norm{v_t}_{L^2(\nu_t)}$ by Cauchy--Schwarz. The exceptional times may depend on $\theta$, so we integrate in time first. We can then apply Fubini and \eqref{eq:flow} to the directional average in the last line. It equals
\[
 \E\!\left[v_t(X)\cdot\int
 (S-\bar\gamma^\rho_{\nu_t,\theta}(S))\,\theta\dd\sigma(\theta)\right]
 =-\E|v_t(X)|^2,\qquad S=\theta\cdot X.
\]
This gives \eqref{eq:energy}.
\end{proof}
\endgroup

\subsection{Uniform velocity convergence and separation of distances}\label{app:local}

\paragraph{The velocity on the transition band.}
Under the hypotheses of Proposition~\ref{prop:geometry}, let $\nu_j\Rightarrow\mu$. If the conditional means of Section~\ref{sec:energy} failed to converge uniformly to $T_\theta(s)$ for all directions and bounded $s$, we could choose a subsequence with $\theta_j\to\theta$ and $s_j\to s$ on which the error stays bounded away from zero.

Put $a_j=G_{\nu_j,\theta_j}(s_j-)$ and $b_j=G_{\nu_j,\theta_j}(s_j)$. Since $(\nu_j)_{\theta_j}\Rightarrow\mu_\theta$ and $G_{\mu,\theta}$ is continuous, comparison at $s\pm\delta$ gives, for every $\delta>0$,
\[
 G_{\mu,\theta}(s-\delta)\le\liminf_j a_j
 \le\limsup_j b_j\le G_{\mu,\theta}(s+\delta).
\]
Letting $\delta\downarrow0$ gives $a_j,b_j\to u=G_{\mu,\theta}(s)\in(0,1)$.

Set $z=G_{\rho,\theta}^{-1}(u)=T_\theta(s)$. The target distribution functions are continuous and strictly increasing, so $G_{\rho,\theta}(z-\delta)<u<G_{\rho,\theta}(z+\delta)$ for every $\delta>0$. Since $\rho_{\theta_j}\Rightarrow\rho_\theta$, for all large $j$ we have
\[
 G_{\rho,\theta_j}(z-\delta)<a_j\le b_j<G_{\rho,\theta_j}(z+\delta).
\]
Thus $G_{\rho,\theta_j}^{-1}$ takes values within $\delta$ of $z$ throughout $[a_j,b_j]$. The same holds for its average over $(a_j,b_j)$ when $a_j<b_j$ and for its value at $a_j$ when $a_j=b_j$. The conditional means therefore tend to $z$, as does $T_{\theta_j}(s_j)$, contradicting the choice of subsequence. Averaging in \eqref{eq:flow} gives $v_{\nu_j}\to v_\mu$ uniformly on compact sets.

\paragraph{A positive sliced distance outside a ball.}
For any fixed $\mu\in\cP_2(\R^2)$ and $s>0$, we claim that
\[
 \inf_{W_2(\nu,\mu)\ge s}\SW_2(\nu,\mu)>0.
\]
Otherwise there would be $\eta_n$ with $W_2(\eta_n,\mu)\ge s$ and $\SW_2(\eta_n,\mu)\to0$. By the reverse triangle inequality, $\SW_2(\eta_n,\delta_0)\to\SW_2(\mu,\delta_0)$. In the plane $\int |x|^2\dd\eta_n=2\SW_2^2(\eta_n,\delta_0)$, so the second moments converge to that of $\mu$, giving tightness. For any weak subsequential limit $\eta$, Fatou's lemma and lower semicontinuity of the projected costs give $\SW_2(\eta,\mu)=0$. Thus $\eta_n\Rightarrow\mu$. Together with convergence of second moments this gives $W_2(\eta_n,\mu)\to0$, a contradiction.

\section{Full support and perturbations of the source}\label{app:rigidity}

\subsection{Criticality for atomless sources}\label{app:criticality}
The following result was shown in 
\citet[Proposition~1, part~2]{brosse2026critical}. Here we give an alternative proof. 
\begin{proposition}\label{prop:atomless-criticality}
Let $\mu,\rho\in\cP_2(\R^d)$ and suppose that $\mu$ is atomless. Under uniform slicing, $\mu$ is Wasserstein critical for $F_\rho$ if and only if it is Lagrangian critical. Each condition is equivalent to $v^\rho_\mu=0$ $\mu$-almost everywhere.
\end{proposition}

\begin{proof}
An atomless source can be singular, so a $W_2$ geodesic may split mass. We therefore allow the displacement to be random even after fixing the starting point. For the converse, each projected transport gives a $W_2$ geodesic that is also a Lagrangian perturbation.

\emph{First variation.} Let $X\sim\mu$ and let $D$ be any square-integrable random vector on the same probability space. Write $\mu_t$ for the law of $X+tD$. We claim that
\begin{equation}\label{eq:atomless-variation}
 \left.\frac{\dd}{\dd t}\right|_{t=0+} F_\rho(\mu_t)
 =-\E[v^\rho_\mu(X)\cdot D].
\end{equation}
For related formulas when $D$ is a function of $X$, see \citet[Proposition~4.7(c)]{vauthier2025} and \citet[Proposition~1]{diaz2026barycenters}.

For an independent copy $X'$ of $X$, we have $X\ne X'$ almost surely. For each such pair, the directions orthogonal to $X-X'$ have zero $\sigma$-measure. Fubini therefore gives $\mathbb P(\theta\cdot X=\theta\cdot X')=0$ for almost every $\theta$, so $\mu_\theta$ is atomless in these directions.

Fix such a direction. Put $S=\theta\cdot X$, $H=\theta\cdot D$ and $S_t=S+tH$. Let $G_t$ be the distribution function of $S_t$ and set $Q=G_{\rho,\theta}^{-1}$. To couple all the ranks, take a single uniform random variable $V$ on $(0,1)$ independent of $(X,D)$ and set
\[
 U_t=(1-V)G_t(S_t-)+V G_t(S_t).
\]
By Section~\ref{sec:energy}, $U_t$ is uniform on $(0,1)$ and $Z_t=Q(U_t)$ couples optimally with $S_t$. Since $S_t\to S$ almost surely and $G_0$ is continuous, $G_t\to G_0$ uniformly as $t\downarrow0$. Both rank endpoints thus converge almost surely to $U_0=G_0(S)$. The monotone function $Q$ is continuous at $U_0$ almost surely, so $Z_t\to Z_0$ almost surely. The convergence also holds in $L^2$ since all $Z_t$ have the same law $\rho_\theta\in\cP_2(\R)$.

Write $c_t=\tfrac12\E|S_t-Z_t|^2$. Using $Z_0$ as a competitor at time $t$ and $Z_t$ as a competitor at time zero gives
\[
 \E[(S-Z_t)H]\le
 \frac{c_t-c_0}{t}-\frac t2\E[H^2]
 \le \E[(S-Z_0)H],\qquad t>0.
\]
Both bounds converge to $\E[(S-Z_0)H]$. Since $|S|\le |X|$, $|H|\le |D|$ and $\E|Z_t|^2\le\int |z|^2\dd\rho(z)$, Cauchy--Schwarz bounds both sides uniformly in $\theta$ and $t$. We may therefore average by dominated convergence. Substituting $Z_0=\bar\gamma^\rho_{\mu,\theta}(S)$ and using \eqref{eq:flow} gives \eqref{eq:atomless-variation}.

If $v^\rho_\mu=0$ $\mu$-almost everywhere, the derivative vanishes for $D=\xi(X)$ and for every geodesic displacement $D=Y-X$, where $(X,Y)$ is an optimal coupling. These displacements generate all constant-speed $W_2$ geodesics from $\mu$ on $[0,1]$ \citep[Theorem~7.2.2]{ambrosio2008gradient}.

\emph{Testing one direction at a time.} For almost every $\theta$, set
\[
 D_\theta(X)=
 \bigl(\bar\gamma^\rho_{\mu,\theta}(\theta\cdot X)-\theta\cdot X\bigr)\theta .
\]
The coupling $(X,X+D_\theta(X))$ is optimal. Indeed, its projection onto $\theta$ is optimal and the displacement has no orthogonal component, so its cost attains the lower bound given by projection. Thus the law of $X+tD_\theta(X)$ is both a Lagrangian perturbation and a $W_2$ geodesic. Either criticality condition gives $\E[v^\rho_\mu(X)\cdot D_\theta(X)]=0$ by \eqref{eq:atomless-variation}. Averaging in $\theta$ gives $\E|v^\rho_\mu(X)|^2=0$ by \eqref{eq:flow}, since $\int\E|D_\theta(X)|^2\dd\sigma(\theta)=2F_\rho(\mu)<\infty$.
\end{proof}

\subsection{Why a spurious critical point needs a hole}\label{app:full-support}

\begingroup
\renewcommand{\proofname}{Proof of Proposition~\ref{prop:full-support}.}
\begin{proof}
We return to arbitrary dimension and allow atoms. For \eqref{eq:identity} we need a convex function whose subdifferential at $p$ contains $r$. To use criticality we also need it to contain the conditional mean in \eqref{eq:flow}. We verify both properties for the primitive of the nondecreasing function $\widetilde T_\theta=G_{\rho,\theta}^{-1}\circ G_{\mu,\theta}$.

On each bounded interval $G_{\mu,\theta}$ stays uniformly away from $0$ and $1$. Indeed, for each direction two open balls project beyond the ends of the interval, have positive mass by full support, and work for nearby directions. A finite cover and the second moment of $\rho$ give a locally uniform bound on $\widetilde T_\theta$. We may thus set $\psi_\theta(s)=\int_0^s\widetilde T_\theta(t)\dd t$.

Fix $s$ and put $a=G_{\mu,\theta}(s-)$, $b=G_{\mu,\theta}(s)$. For $t<s<t'$, full support gives $G_{\mu,\theta}(t)<a\le b<G_{\mu,\theta}(t')$. By monotonicity, for every $u\in[a,b]$,
\[
 \widetilde T_\theta(t)\le G_{\rho,\theta}^{-1}(u)\le\widetilde T_\theta(t').
\]
Letting $t\uparrow s$ and $t'\downarrow s$ gives
\[
 G_{\rho,\theta}^{-1}(u)\in
 [\widetilde T_\theta(s-),\widetilde T_\theta(s+)]
 =\partial\psi_\theta(s).
\]
For $p=G_{\mu,\theta}^{-1}(u)$ we have $G_{\mu,\theta}(p-)\le u\le G_{\mu,\theta}(p)$, so taking $s=p$ gives $r=G_{\rho,\theta}^{-1}(u)\in\partial\psi_\theta(p)$.

If $a<b$, the interval $\partial\psi_\theta(s)$ also contains the average of $G_{\rho,\theta}^{-1}$ over $(a,b)$. If $a=b$, it contains $G_{\rho,\theta}^{-1}(a)$. Thus in both cases the definition in Section~\ref{sec:energy} gives $\bar\gamma^\rho_{\mu,\theta}(s)\in\partial\psi_\theta(s)$.

We now average the supporting lines across directions. The local bound above makes $V(x)=\int\psi_\theta(\theta\cdot x)\dd\sigma$ finite and convex. For $p=\theta\cdot x$, integration of the subgradient inequality yields
\[
 V(x+h)-V(x)
 \ge \left(\int\bar\gamma^\rho_{\mu,\theta}(\theta\cdot x)
                  \theta\dd\sigma\right)\cdot h
 =\big(x/d+v_\mu(x)\big)\cdot h .
\]
Here we used \eqref{eq:flow} and $\int\theta\theta^{\mathsf T}\dd\sigma=I/d$. Barycentric Lagrangian criticality gives $x/d\in\partial V(x)$ on a set of full $\mu$ measure. Full support makes this set dense. Since the graph of $\partial V$ is closed, the inclusion holds everywhere. Applying the subgradient inequalities at both $x$ and $x+h$ gives
\[
 0\le V(x+h)-V(x)-x\cdot h/d\le |h|^2/d.
\]
Thus $\nabla V(x)=x/d$, so $V(x)=|x|^2/(2d)$ since $V(0)=0$. Returning to the angular average in Section~\ref{sec:rigidity}, we find $\bar\phi(x)=|x|^2/(2d)-V(x)=0$. To justify integrating this identity against the two laws, use the supporting line at zero. Since $\psi_\theta(s)\ge\widetilde T_\theta(0)s\ge-C|s|$, the negative part of $\psi_\theta(\theta\cdot x)$ is at most $C|x|$. Hence
\[
 \int|\psi_\theta(\theta\cdot x)|\dd\sigma
 \le V(x)+2C|x|.
\]
Both $\mu$ and $\rho$ have finite second moments, so Fubini applies also to $\phi_\theta$. In \eqref{eq:identity} set $\nu=\rho$, hence $q=r$. The first difference integrates to zero and the remainder is nonnegative. This gives $-F(\mu)\ge0$, so $\mu=\rho$.
\end{proof}
\endgroup

\subsection{Fixed displacements and mixtures}\label{app:perturbations}

The distance $W_\infty$ is the infimum, over couplings, of the essential supremum of the displacement. Let $\mu,\rho,P$ be as in Proposition~\ref{prop:geometry} and set $a_P=\operatorname{dist}(\supp P,\supp\mu)>0$. If $W_\infty(\nu,\mu)<a_P$, some coupling moves almost every particle by less than $a_P$, so $\int P\dd\nu=0$. Thus \eqref{eq:comparison} gives $F(\nu)-F(\mu)\ge (m/2)\SW_2^2(\nu,\mu)$. Thus $\mu$ is a strict $W_\infty$ local minimizer.

For example, fix a unit vector $e$ and let $X\sim\mu$. The symmetric split translation replaces $X$ by $X+t\xi e$, where $\xi$ is an independent fair sign. This is the perturbation used by \citet[Proposition~5.2]{vauthier2025} to lower the loss for sources with a uniform component on a segment, for absolutely continuous planar targets with uniformly bounded projection densities. Our smooth source has no such component. Every particle moves by $|t|$, and independence makes the second moment increase by $t^2$. The perturbed law thus differs from $\mu$ and its loss is strictly higher for small $t\ne0$.

Even for an unbounded displacement, a fixed joint law of $X\sim\mu$ and $Z\in L^2$ gives
\[
 \mathbb P(X+tZ\in\supp P)
 \le \frac{t^2}{a_P^2}\E\big[|Z|^2\mathbf 1_{\{|tZ|\ge a_P\}}\big]=o(t^2).
\]
By \eqref{eq:comparison} any decrease in loss along this perturbation is $o(t^2)$.

To see why the fixed law of $Z$ matters, form a mixture by replacing $X$ with $Y\sim\rho$ on an event of probability $b$ independent of $(X,Y)$. The mean squared displacement is $b\,\E|Y-X|^2$, so we take $b=t^2$ to match the order of $\E|tZ|^2$. For $0<|t|<1$, let $I_t$ denote the indicator of this event. Then
\[
 (1-I_t)X+I_tY=X+tZ_t\sim\mu_{t^2},\qquad Z_t=I_t(Y-X)/t .
\]
Although $\E|Z_t|^2=\E|Y-X|^2$ is constant, this entire second moment comes from the event $I_t=1$, whose probability tends to zero. Thus the tail expectation in the preceding estimate need not vanish. In fact $\mu_{t^2}$ lies at $W_2$ distance of order $|t|$ from $\mu$ and lowers the loss by order $t^2$. Both orders follow by setting $b=t^2$ in the bounds from \eqref{eq:mixture} and \eqref{eq:quadratic},
\[
 bF(\mu)\le F(\mu)-F(\mu_b)
 \le C_0 W_2^2(\mu_b,\mu)\le C_0 b W_2^2(\mu,\rho).
\]

By \eqref{eq:uniform-sliced-stability} and Corollary~\ref{cor:nonconvergence}, every solution from $\mu_b$ for sufficiently small $b>0$ satisfies
\[
 (1-\sqrt{1-b})D\le\SW_2(\nu_t,\mu)
 \le C\sqrt b\,W_2(\rho,\mu)\qquad (t\in I).
\]
Here $D=\SW_2(\mu,\rho)$. The lower bound is positive for each fixed $b$ and the upper bound tends to zero as $b\downarrow0$.

\section{Which holes admit the axial sign condition?}\label{app:geometry}

\subsection{Details for Lemma~\ref{lem:cross}}\label{app:cross}

\emph{The axial sign.} For a nonzero real $p\in C_c^\infty((-1/8,1/8))$, set
\[
 \varphi=p'*\widetilde{p'}=-(p*\widetilde p)'',\qquad
 \widetilde f(s)=f(-s).
\]
Then $\varphi$ is even with support in $(-1/4,1/4)$ and $\int\varphi=(\int p')^2=0$. For $h_0=\varphi^{(4)}$, integration by parts gives
\[
 h_0(s)=\int p'''(t)p'''(t-s)\dd t,\qquad
 h_0(0)+h_0(s)=\tfrac12\|p'''+p'''(\cdot-s)\|_2^2>0 .
\]
If the norm vanished, then $p'''(t)=-p'''(t-s)=p'''(t-2s)$ for every $t$. This would make $p'''$ zero if $s=0$ and periodic otherwise, both impossible for a nonzero compactly supported function. Put $\delta=h_0(0)+\min h_0>0$. For all sufficiently large $M$, continuity gives $h_0(s)\ge h_0(0)-\delta/2$ when $|s|\le(2/M)^{1/4}$. At least one coordinate of each $y\in\overline\Omega$ satisfies this bound on $|s|$, so $h_0(y_1)+h_0(y_2)\ge\delta/2$.

\emph{Preserving both projections.} Fix such an $M$ and take a smooth even probability bump $j$ supported in $[-a,a]$. For $s\in\supp\varphi$ and $t\in\supp j$,
\[
 \Phi(s,t)\le\frac1{16}+\left(1+\frac M{16}\right)a^2<\frac14
\]
for sufficiently small $a>0$. By symmetry $\supp U_0\subset\{\Phi<1/4\}$. Narrowing $j$ preserves both axial projections, since
\[
 \int_{\R}U_0(s,t)\dd t
 =\varphi(s)\int_\R j(t)\dd t+j(s)\int_\R\varphi(t)\dd t=\varphi(s).
\]
Hence $\mathcal AU_0\ge\delta/2$ on $\overline\Omega$.

\emph{The outward velocity.} Let $K=\max_{\overline\Omega}|\mathcal A(\vartheta\circ\Phi)|$. This is finite since $\vartheta\circ\Phi$ is smooth and compactly supported. Choosing $\kappa>0$ with $\kappa K<\delta/4$ in \eqref{eq:profiles} gives $\mathcal AU\ge\delta/2-\kappa K>\delta/4$ on $\overline\Omega$. On $1/2\le\Phi\le3/4$, the identities $y\cdot\nabla\Phi=2\Phi+2M y_1^2y_2^2$ and $|y|^2=\Phi-M y_1^2y_2^2$ give
\[
 |\nabla\Phi|\ge\frac{y\cdot\nabla\Phi}{|y|}
 \ge\frac{2\Phi}{|y|}\ge 2\sqrt{\Phi}\ge\sqrt2 .
\]
Thus in \eqref{eq:unitband} we may take $c_\chi=\sqrt2\,\kappa\min_{s\in[1/2,3/4]}(-\vartheta'(s))>0$, since $[1/2,3/4]\subset(1/4,7/8)$.

\subsection{An annular hole}

Keep the four distant bumps and take $\Phi(y)=(|y|^2-1)^2/\tau^2$, $0<\tau<1/2$. Define $\zeta$ and $\Omega$ from this $\Phi$ as in Section~\ref{sec:profiles}. The hole $\{\Phi<1\}$ is a thin annulus about the unit circle. We seek a square-invariant $U_0$ supported in $\{\Phi<1/4\}$ with $\mathcal AU_0>0$ on $\overline\Omega=\{\Phi\le2\}$.

\emph{From the circle to the two axes.} For a scalar measure on the circle, the first marginal already determines the distribution of $y_2^2=1-y_1^2$. With a vector measure we can prescribe one marginal per component independently. Taking the divergence combines the components and differentiates each chosen marginal once. Indeed, for a smooth compactly supported vector field $W$,
\[
 \Rad(\operatorname{div}W)(e_1,s)=\partial_s\int_\R W_1(s,t)\dd t,
\]
since the transverse derivative integrates to zero. The same formula holds with the axes exchanged. We therefore choose a vector measure $V$ on the circle whose $i$th component projects to $p(s)\dd s$ on the $i$th axis. Both projections of its divergence then equal $p'$ before smoothing. We take $p\in C_c^5(\R)$ supported in $[-1,1]$ and odd so that $p'$ is even.

Each semicircle contributes half of the desired marginal if we use $|\mathrm d y_1|=|y_2|\dd\mathcal H^1$ on the upper and lower arcs. Exchanging coordinates gives the second component. With a radial probability mollifier $\xi_\delta$ of radius $\delta$, set
\[
 \mathrm dV(y)=\tfrac12\big(|y_2|p(y_1),|y_1|p(y_2)\big)
 \dd\mathcal H^1(y)\quad(y\in\ang),\qquad U_0=\operatorname{div}(\xi_\delta*V).
\]
Oddness of $p$ makes $U_0$ square-invariant. If $j_\delta$ denotes the common coordinate marginal of $\xi_\delta$, the projection formula above gives
\[
 \Rad U_0(e_i,s)=(j_\delta*p)'(s),\qquad
 \mathcal AU_0(y)=\sum_{i=1}^2(j_\delta*p^{(5)})(y_i).
\]

\emph{A constant sum on the circle.} Before smoothing, we need $h=p^{(5)}$ to satisfy $h(y_1)+h(y_2)>0$ whenever $y_1^2+y_2^2=1$. The choice $h(s)=1-s^2$ on $[-1,1]$ would give the constant sum $1$. However, $p$ and its first four derivatives vanish at both endpoints, so integration by parts gives
\[
 \int_{-1}^1 s^{2k}h(s)\dd s=0\qquad(k=0,1,2).
\]
The case $k=0$ rules out $1-s^2$, whose integral is $4/3$. In fact, $h$ must change sign.

We can still make the sum constant. Since $p$ is odd, $h$ is even and we can write $h(s)=H(2s^2-1)$ for $|s|\le1$. On the unit circle, setting $z=2y_1^2-1$ gives $2y_2^2-1=-z$. Thus the sum is $H(z)+H(-z)$, and it suffices to make the even part of $H$ a positive constant.

For any admissible $p$, the three moment conditions on $p^{(5)}$ hold automatically. To make the sum constant, take $p(s)=s(1-s^2)_+^6 q(s^2)$ with $\deg q\le3$. The factor $s$ gives oddness and the sixth-order zeros give $C^5$ regularity at the endpoints. On $[-1,1]$, the fifth derivative is even of degree at most fourteen, so $H$ has degree at most seven. We use the four coefficients of $q$ to cancel the $z^2,z^4,z^6$ terms in $H$ and fix the scale. One such choice is
\[
 p(s)=s(1-s^2)_+^6(-1+24s^2+165s^4-286s^6).
\]
For $|s|\le1$, direct differentiation gives
\[
 p^{(5)}(s)=360+zQ(z^2),\qquad z=2s^2-1,
\]
for a polynomial $Q$ of degree at most three. The odd terms cancel, giving $p^{(5)}(y_1)+p^{(5)}(y_2)=720$ on the unit circle.

By continuity, choose $\tau$ small enough that $p^{(5)}(y_1)+p^{(5)}(y_2)>360$ throughout $\overline\Omega$. Then $\mathcal AU_0>0$ there for small $\delta$ by uniform convergence of $j_\delta*p^{(5)}$ to $p^{(5)}$. Taking $2\delta+\delta^2<\tau/2$ also ensures $\supp U_0\subset\{\Phi<1/4\}$.

The cutoffs in \eqref{eq:profiles} preserve the strict axial sign for small $\kappa>0$. The geometry of the band now has two parts. On both components of $1/2\le\Phi\le3/4$, $|\nabla\Phi|=4|y|\sqrt\Phi/\tau$ is bounded away from zero. The velocity points toward the origin on the inner band and away from it on the outer band. Both directions decrease $\chi$ across the respective bands, giving \eqref{eq:unitband}.

Here $\Phi$ need not increase along every ray. Instead, $\nabla\Phi$ is nonzero on both boundary circles $\{\Phi=1\}$, so points with $\Phi>1$ approach each boundary point. By \eqref{eq:source} the support is therefore
\[
 \supp\mu=\{\Phi\ge1\}
 =\{|x|^2\le1-\tau\}\cup\{|x|^2\ge1+\tau\}.
\]
The new profile still has compact support in the hole and the background still agrees with $\br{x}^{-5}$ outside $\Omega$. The projection, inversion and positivity arguments of Sections~\ref{sec:slices}--\ref{sec:positive} thus apply unchanged. They yield the same conclusions of Theorem~\ref{thm:stable} and Corollary~\ref{cor:nonconvergence}, now with two support components for the source. Both densities remain nonradial.

\subsection{A convexity obstruction}

Let $E$ be nonempty, bounded, open, convex and square-invariant. For square-invariant $U\in C_c^\infty(E)$, we show that even the weak inequality $\mathcal AU\ge0$ in $E$ forces both coordinate projections of $U$ to vanish. Write $\mathcal AU(x)=h(x_1)+h(x_2)$ with $h=\partial_s^4\Rad U(e_1,\cdot)$ and let $\ell=\sup_{x\in E}x_1$. Since $h$ is even and the projection has compact support in $(-\ell,\ell)$, $\int_0^\ell h(s)\dd s=0$. We therefore seek a segment in $\overline E$ along which the two coordinates traverse $[0,\ell]$ in opposite directions.

By compactness $(\ell,a)\in\overline E$ for some $a$. Reflecting across the first axis and taking the midpoint gives $(\ell,0)\in\overline E$ by convexity. By symmetry $\overline E$ contains $\pm\ell e_i$ for $i=1,2$, and by convexity it contains the closed diamond $|x_1|+|x_2|\le\ell$. By continuity $\mathcal AU\ge0$ on $\overline E$. On the edge $(s,\ell-s)$ the nonnegative sum $h(s)+h(\ell-s)$ integrates to $2\int_0^\ell h(s)\dd s=0$. Hence $h(\ell-s)=-h(s)$ for $0\le s\le\ell$. In particular $h(0)=-h(\ell)=0$, which already rules out strict positivity at the origin.

To prove vanishing on the whole interval, take $0\le s\le t\le\ell$. The point $(s,\ell-t)$ lies in the diamond because $s+\ell-t\le\ell$. Applying the same sign there gives $0\le h(s)+h(\ell-t)=h(s)-h(t)$. Thus $h$ is nonincreasing on $[0,\ell]$ with both endpoint values zero, so $h\equiv0$. Both coordinate projections have zero fourth derivative and compact support, so both vanish. On a centered disk, averaging $U$ over square symmetries preserves a strict axial sign. Thus even a nonsymmetric $U$ cannot give that sign there. This argument leaves open other angular weights.

\section{Weighted Fourier inversion and the transported densities}\label{app:inversion}

The key estimate in the proof of Lemma~\ref{lem:inversion} concerns the Fourier remainder on an annulus of radius $t$ near zero. After rescaling, the remainder and its derivatives are $O(t^3)$. The area factor $t^2$ then yields the power five in the spatial decay after dyadic summation.

\begingroup
\renewcommand{\proofname}{Proof of Lemma~\ref{lem:inversion}.}
\begin{proof}
Set $\Psi_\varepsilon(r\theta)=\widehat q_{\varepsilon,\theta}(r)$, $r>0$, and $\Pi_\varepsilon(\xi)=1-V_\varepsilon|\xi|^2/2$. By evenness,
\[
 (\Psi_\varepsilon-\Pi_\varepsilon)(r\theta)
   =\int K(rs)q_{\varepsilon,\theta}(s)\dd s,\qquad
 K(z)=\cos z-1+z^2/2 .
\]
To estimate the inverse transform on rescaled annuli, we need radial derivatives of the remainder. Differentiating the oscillatory factor repeatedly would introduce powers of $s$ beyond the moments available in \eqref{eq:q}. Instead, transfer the dilation to the density. Suppressing the parameters of $q$, we have
\[
 \int K(e^t rs)q(s)\dd s=\int K(rs)e^{-t}q(e^{-t}s)\dd s.
\]
Differentiating at $t=0$ replaces $r\partial_r$ on the left by $Lq=-\partial_s(sq)$ on the right. The operator $r\partial_r$ has the same form after rescaling each annulus. Since $L$ preserves \eqref{eq:q} and $K$ grows at most quadratically, we may repeat the argument. Thus applying $(r\partial_r)^\ell\partial_{\theta,\varepsilon}^\alpha$ to the remainder replaces $q$ in its integral representation by $L^\ell\partial_{\theta,\varepsilon}^\alpha q$. For $0<r\le1$ all the resulting integrals are bounded by a constant times
\[
 \int\min\{|rs|^4,|rs|^2\}\br{s}^{-4}\dd s=O(r^3),
\]
as seen by splitting at $|s|=1/r$. The split also explains why the bound is cubic even though $K$ vanishes to fourth order. On the two regions we have
\[
 \begin{aligned}
 r^4\int_{|s|\le 1/r}|s|^4\br{s}^{-4}\dd s
    &\le 2r^4(1/r)=2r^3,\\
 r^2\int_{|s|>1/r}|s|^2\br{s}^{-4}\dd s
    &\le 2r^2\int_{1/r}^\infty s^{-2}\dd s=2r^3.
 \end{aligned}
\]
Using the quartic bound on the whole line would require a fourth moment that \eqref{eq:q} does not provide. For $r\ge1$, use the same dilation with $\cos$ in place of $K$ and integrate by parts in $s$. This gives rapid decay of $\Psi_\varepsilon$ with all these derivatives.

We next convert the cubic bound to spatial decay. The common quadratic polynomial $\Pi_\varepsilon$ is smooth at the origin. Multiplying it by a smooth compactly supported cutoff equal to one near zero gives a term with rapidly decreasing inverse transform. Subtract this term from $\Psi_\varepsilon$ on the Fourier side and split the remaining low frequencies by a smooth dyadic partition into annuli $|\xi|\asymp t$, $t=2^{-j}$, $j\ge0$.

After rescaling $\xi=tz$, each piece and its derivatives in $z$ are $O(t^3)$ on a fixed annulus, since $r\partial_r$ and angular derivatives span the derivatives there with smooth bounded coefficients. The area element gives another factor $t^2$, yielding a size bound of order $t^5$. For $t|x|>1$ each integration by parts contributes $(t|x|)^{-1}$. We need more than five integrations to sum these bounds geometrically over the larger annuli. Taking six bounds the inverse transform of one piece by
\[
 C t^5(1+t|x|)^{-6}.
\]
For $|x|>1$, splitting the sum at $t|x|=1$ gives
\[
 \sum_{t\le |x|^{-1}} t^5\le C |x|^{-5},\qquad
 \sum_{t>|x|^{-1}} t^5(t|x|)^{-6}
 = |x|^{-6}\sum_{t>|x|^{-1}}t^{-1}\le C |x|^{-5}.
\]
In both geometric sums the largest term occurs at $t\asymp |x|^{-1}$. For $|x|\le1$, it suffices to sum $t^5$. The cutoff polynomial and high frequencies give rapidly decreasing terms. All estimates hold after up to two $\varepsilon$ derivatives.

The inverse transform is smooth by rapid decay at infinity in frequency, and real by the symmetries. Its spatial decay ensures integrability and its transform equals $\Psi_\varepsilon$ everywhere by continuity, with value one at zero. Restriction to each frequency line and Fourier uniqueness give precisely the claimed projections.
\end{proof}
\endgroup

\paragraph{Derivative bounds for the transported densities.}
Let $q=q_{\varepsilon,\theta}$ be the density of $(T_{\varepsilon,\theta})_\#(g_\theta\dd s)$ from Section~\ref{sec:reconstruct}. To check \eqref{eq:q} at fixed $R$, write $y=T(s)=T_{\varepsilon,\theta}(s)$. We have $\br{y}\asymp\br{s}$ and $q(T(s))=g_\theta(s)/T'(s)$. A $y$ derivative acts in $s$ coordinates as $(T')^{-1}\partial_s$. For a parameter $\alpha$ (the angle or $\varepsilon$), the inverse coordinate $s=s_\alpha(y)$ also varies when $y$ is held fixed. Differentiating $T_\alpha(s_\alpha(y))=y$ gives
\[
 0=(\partial_\alpha T_\alpha)(s)+T_\alpha'(s)\partial_\alpha s_\alpha(y).
\]
Consequently the two differentiation operators in $s$ coordinates are
\[
 (T')^{-1}\partial_s,\qquad
 \partial_\alpha-\frac{\partial_\alpha T}{T'}\partial_s .
\]
By \eqref{eq:maps} and \eqref{eq:H}, the $j$th $s$ derivatives of $(T')^{-1}$ and $(\partial_\alpha T)/T'$ are respectively $O_R(\br{s}^{-j})$ and $O_R(\br{s}^{1-j})$, also after parameter derivatives. Thus a $y$ derivative gains one power of decay, and a parameter derivative at fixed $y$ preserves the decay. Starting with $g_\theta/T'$ and using \eqref{eq:projected} gives \eqref{eq:q} by induction.

\section{The axial limit and the size of the loss}\label{app:axial}
\subsection{The contribution of the four distant bumps}\label{app:bumps}

\begingroup
\renewcommand{\proofname}{Proof of Lemma~\ref{lem:axial}.}
\begin{proof}
\emph{First variation.} We differentiate the transported projections, then invert the result to separate the contributions of the four bumps, the background and the linear correction. Write a dot for differentiation in $\varepsilon$ at zero. Since $\dot{\av a}=-\av m/V_0=0$, \eqref{eq:maps} gives $\dot T_\theta(s)=H_\theta(s)-m_\theta s/V_0$. For a smooth compactly supported test function $f$, differentiate the pushforward identity of Section~\ref{sec:reconstruct} to obtain
\[
 \begin{aligned}
 \left.\partial_\varepsilon\right|_0
 \int f(s)q_{\varepsilon,\theta}(s)\dd s
 &=\left.\partial_\varepsilon\right|_0
 \int f(T_{\varepsilon,\theta}(s))g_\theta(s)\dd s\\
 &=\int f'(s)\dot T_\theta(s)g_\theta(s)\dd s.
 \end{aligned}
\]
The integrable bounds in \eqref{eq:expansion} allow differentiation under the Radon integral, so the derivative on the left pairs $f$ with $\Rad\eta_R(\theta,\cdot)$. Integration by parts on the right gives
\begin{equation}\label{eq:slice-variation}
 \Rad\eta_R(\theta,s)
 =-\partial_s\big[g_\theta(s)(H_\theta(s)-m_\theta s/V_0)\big].
\end{equation}
The Fourier estimates in Appendix~\ref{app:inversion} justify \eqref{eq:radon} for $\eta_R$. Applying it to \eqref{eq:slice-variation} combines the filter $|D_s|$ with the derivative $\partial_s$. Writing $\D=|D_s|\partial_s$, we obtain
\begin{equation}\label{eq:variation}
 \eta_R(y)=-\tfrac12\int
 \D\big[g_\theta(H_\theta-m_\theta s/V_0)\big](\theta\cdot y)\dd\sigma(\theta).
\end{equation}

\emph{The linear correction and the background.} We first show that these two terms contribute only $O(R^{-1})$ to $R\eta_R$. Although $\av m=0$, the factor $\D[s g_\theta](\theta\cdot y)$ multiplying $m_\theta$ in \eqref{eq:variation} depends on the direction. To bound it we use $\|\D q\|_\infty\le C\|q\|_{W^{4,1}(\R)}$. Indeed, integrate $|r|^2|\widehat q(r)|$ over $|r|\le1$ and $|r|>1$, using $|r|^4|\widehat q(r)|\le\|q^{(4)}\|_1$ on the second region. By \eqref{eq:projected}, $\norm{s g_\theta}_{W^{4,1}}=O(R)$ uniformly. Together with the factor $R$ in $R\eta_R$, this offsets the denominator $V_0\asymp R^2$. The correction is thus bounded by $C(R^2/V_0)\int |m_\theta|\dd\sigma$, so we need the angular average of $|m_\theta|$ to supply the factor $R^{-1}$.

The bump at $Re$ projects near the origin only within an angle of order $R^{-1}$ of the normals to $e$. Elsewhere we use the decay of $sH_\theta(s)$. Since $|sH_\theta(s)|\le C\br{s}^{-2}$ and $B$ has support in $[-1,1]$,
\[
 |m_\theta|\le C\left(R^{-2}+\sum_{i=1}^2\br{R\theta_i}^{-2}\right),
 \qquad
 \int |m_\theta|\dd\sigma=O(R^{-1}).
\]
Here $\int(1+R^2\theta_i^2)^{-1}\dd\sigma=(1+R^2)^{-1/2}$ by the tangent substitution. For the background term $R^{-2}J_\theta H_\theta$, the same operator bound gives $O(R^{-1})$ in $R\eta_R$ directly.

\emph{A single bump.} For a bump centered at $Re$, differentiating its projected center $R\theta\cdot e$ in the angular variable would introduce a factor of $R$. To compare nearby directions at a fixed center, give the center its own variable $t$ and put $K_y(\theta,t)=\D[B(\cdot-t)H_\theta](\theta\cdot y)$. Inserting \eqref{eq:projected} into \eqref{eq:variation} and using the two error estimates above, we obtain
\[
 R\eta_R(y)=-\frac{1}{2Z_R}\sum_{e\in\mathcal E}
 R\int K_y(\theta,R\theta\cdot e)\dd\sigma(\theta)+O(R^{-1})
 \qquad(y\in\overline\Omega).
\]
Since $\D$ is nonlocal, a bump can contribute even when its projection misses $\theta\cdot y$. We therefore need decay in the center $t$. The compact support of $B$ and \eqref{eq:H} give
\[
 \norm{B(\cdot-t)H_\theta}_{W^{5,1}}
 +\norm{B(\cdot-t)\partial_\theta H_\theta}_{W^{4,1}}
 \le C\br{t}^{-3}.
\]
Here $\partial_\theta$ denotes angular differentiation at fixed $t$. The extra spatial derivative controls differentiation of the evaluation point, since $\D$ commutes with $\partial_s$. Thus $|K_y|+|\partial_\theta K_y|\le C\br{t}^{-3}$ uniformly for $y\in\overline\Omega$. For each $e\in\mathcal E$ we claim
\begin{equation}\label{eq:angular}
 R\int K_y(\theta,R\theta\cdot e)\dd\sigma(\theta)
 =\frac1{2\pi}\sum_{\substack{\theta\in\ang\\\theta\perp e}}
   \int_\R K_y(\theta,t)\dd t + O(R^{-1}).
\end{equation}
The bound on $K_y$ makes the contribution of $|\theta\cdot e|>1/2$ of order $O(R^{-2})$. Each remaining arc is centered at a normal $\theta_0\perp e$. Parametrize the arc by $t=R\theta\cdot e$ in increasing order and write $\theta(t)$ for the direction on this arc. Then
\[
 R\dd\sigma=\frac{\dd t}{2\pi\sqrt{1-(t/R)^2}},
 \qquad |t|\le R/2 .
\]
The angle between $\theta(t)$ and $\theta_0$ is $O(|t|/R)$. Comparing the two directions at the \emph{same} projected center, our angular derivative estimate gives
\[
 |K_y(\theta(t),t)-K_y(\theta_0,t)|
 \le C\,\frac{|t|}{R}\br{t}^{-3}.
\]
The Jacobian factor $(1-(t/R)^2)^{-1/2}$ differs from one by $O(t^2/R^2)$ on the arc. The two replacements together therefore cost at most $C R^{-1}\int_\R |t|\br{t}^{-3}\dd t$. Extending the resulting integrals to the whole line costs $O(R^{-2})$, proving \eqref{eq:angular}.

\emph{Summing over the four centers.} The $W^{4,1}$ bound allows integration in $t$ before applying $\D$. Since $\int_\R B(s-t)\dd t=1$, each integral on the right of \eqref{eq:angular} equals $\D H_\theta(\theta\cdot y)$. By \eqref{eq:cancel} and $|D_s|^2=-\partial_s^2$,
\[
 \D H_\theta=\tfrac12|D_s|^2\partial_s^2\Rad U(\theta,\cdot)
 =-\tfrac12\partial_s^4\Rad U(\theta,\cdot).
\]
The centers $\pm Re_1$ each give the two normals $\pm e_2$, with equal contributions from the opposite normals. Similarly $\pm Re_2$ give $\pm e_1$. Each coordinate term of $\mathcal A U$ occurs four times. Using $Z_R=4+O(R^{-2})$, we obtain uniformly on $\overline\Omega$
\[
 R\eta_R(y)=
 \left(-\tfrac12\right)\tfrac14\,\frac4{2\pi}
 \left(-\tfrac12\right)\mathcal A U(y)+O(R^{-1})
 =\frac{\mathcal A U(y)}{8\pi}+O(R^{-1}).
\]
\end{proof}
\endgroup

\subsection{Size of the positive loss}\label{sec:scale}

Fix the potential profile $U$ from \eqref{eq:profiles}. The calculation also applies to $U_0$, for which the outward velocity on the band vanishes. We show that for large $R$ and $0<\varepsilon\le\varepsilon_0(R)\le1$ in the range of the construction,
\begin{equation}\label{eq:loss-scale}
 F_\rho(\mu)=
 \frac{\varepsilon^2}{16\pi R}
 \sum_{i=1}^2\norm{\partial_s^2\Rad U(e_i,\cdot)}_{L^2(\R)}^2
 +O\!\left(\frac{\varepsilon^2}{R^2}\right).
\end{equation}
The error bound is uniform over this range of $R$ and $\varepsilon$. To find the leading coefficient, we will pair $U$ with the density variation $\eta_R$ from Lemma~\ref{lem:axial}.

\paragraph{From the loss to the projected displacements.}
The displacement vectors average to zero at $\mu$-almost every source particle. Hence the cross term in the change of second moment vanishes after angular averaging. Indeed, for $X\sim\mu$ and $S=\theta\cdot X$, \eqref{eq:flow} gives
\[
 \int \E[S(T_{\varepsilon,\theta}(S)-S)]\dd\sigma
 =\int x\cdot v_\mu(x)\dd\mu(x)=0.
\]
Thus the mean squared displacement equals the increase in the average projected second moment. The construction in Section~\ref{sec:slices} preserves $V_0$ until the final division by $\av a$ in \eqref{eq:maps}, which changes the second moment to $V_0/\av a^2$. It follows that
\[
 2F_\rho(\mu)=\int\E\big[(T_{\varepsilon,\theta}(S)-S)^2\big]\dd\sigma
 =V_0(\av a^{-2}-1).
\]
Recall that $r_\theta$ is the squared $L^2$ norm of $H_\theta(S)-m_\theta S/V_0$. Write $\av r=\int r_\theta\dd\sigma$. Since $0\le r_\theta\le\norm{H_\theta}_\infty^2$ is uniformly bounded, Taylor expansion of the square root in \eqref{eq:maps} gives
\[
 \av a=1-\frac{\varepsilon^2\av r}{2V_0}
 +O(\varepsilon^4\av r/V_0^2),
 \qquad
 2F_\rho(\mu)=\varepsilon^2\av r+O(\varepsilon^4\av r/V_0).
\]

\paragraph{From the displacements to the axial limit.}
To evaluate $\av r$, recall the infinitesimal displacement $\dot T_\theta(s)=H_\theta(s)-m_\theta s/V_0$ from the proof of Lemma~\ref{lem:axial}. Its orthogonality to $S$ gives
\[
 r_\theta=\E[\dot T_\theta(S)^2]=\E[H_\theta(S)\dot T_\theta(S)].
\]
This suggests pairing the density variation $\eta_R$ with $U$. Indeed, the projected variation in \eqref{eq:slice-variation} is $-\partial_s(g_\theta\dot T_\theta)$. Moving its derivative onto the filtered projection of $U$ produces precisely $H_\theta$ by \eqref{eq:cancel}. Inserting \eqref{eq:radon} and integrating by parts therefore gives
\[
 \begin{aligned}
 \int_{\R^2}U\eta_R\dd x
 &=\tfrac12\int\!\!\int_\R
 (|D_s|\Rad U)(\theta,s)\,\Rad\eta_R(\theta,s)\dd s\dd\sigma\\
 &=\int\!\!\int_\R H_\theta(s)\dot T_\theta(s)g_\theta(s)
     \dd s\dd\sigma=\av r .
 \end{aligned}
\]
Fourier inversion bounds $|D_s|\Rad U$ uniformly. Together with \eqref{eq:H}, \eqref{eq:projected} and \eqref{eq:expansion}, this justifies Fubini and eliminates the boundary terms.

Since $\supp U\subset\Omega$, we can now apply Lemma~\ref{lem:axial} to the pairing. Each term of $\int U\mathcal AU$ reduces to the integral of one coordinate projection against its fourth derivative. Integrating twice by parts gives
\[
 8\pi R\av r=\int_{\R^2} U\mathcal AU\dd x+O(R^{-1})
 =\sum_{i=1}^2\norm{\partial_s^2\Rad U(e_i,\cdot)}_{L^2(\R)}^2+O(R^{-1}).
\]
The sum is positive since otherwise both compactly supported profiles would vanish, contradicting $\mathcal AU>0$ on $\overline\Omega$. Substitution in the loss expansion above, with $V_0\asymp R^2$, proves \eqref{eq:loss-scale}. In particular $F_\rho(\mu)\asymp\varepsilon^2/R$ throughout the indicated range.

\section{Global existence by forward Euler steps}\label{app:existence}

We use the forward Euler scheme of \citet[Section~1]{cozzi2025asymptotics}. For the minimizing movement approach see \citet{bonnotte2013unidimensional} and \citet[Theorem~2.5 and Remark~2.6]{cozzi2026convexity}.

\begingroup
\renewcommand{\proofname}{Proof of Proposition~\ref{prop:existence}.}
\begin{proof}
We construct a solution as a limit of forward Euler steps. Passing to the limit in the velocity will use continuity of the projected distribution functions of the limiting law. We ensure this by ruling out concentration uniformly in the step size on every finite time interval.

Decrease the moment exponent if necessary so that $2<p<3$. The lower bound will give uniform integrability of second moments. The upper bound ensures that the target also has a finite $p$th moment. In polar coordinates its tail contributes at most a constant times $\int_1^\infty r^{p-4}\dd r$.

\emph{One Euler step.} For an absolutely continuous $\eta\in\cP_p(\R^2)$, all projections are atomless. By Section~\ref{sec:energy}, the conditional means in \eqref{eq:flow} agree $\eta_\theta$-almost everywhere with the monotone rearrangements $G_{\rho,\theta}^{-1}\circ G_{\eta,\theta}$. Using $\int\theta\theta^{\mathsf T}\dd\sigma=I/2$, define for $\eta$-almost every $x$
\[
 \begin{aligned}
 B_\eta(x)&=\int G_{\rho,\theta}^{-1}\big(G_{\eta,\theta}(\theta\cdot x)\big)
          \theta\dd\sigma(\theta),\\
 E_h(x)&=x+h v_\eta(x)=(1-h/2)x+hB_\eta(x),\qquad 0<h\le1.
 \end{aligned}
\]
For $X\sim\eta$ and each $\theta$, $G_{\eta,\theta}(\theta\cdot X)$ is uniform on $(0,1)$, so $G_{\rho,\theta}^{-1}(G_{\eta,\theta}(\theta\cdot X))$ has law $\rho_\theta$. Jensen's inequality gives $\|B_\eta(X)\|_p\le M_p(\rho)$, where $M_p(\tau)=(\int |z|^p\dd\tau(z))^{1/p}$.

By Fubini, on a set of full $\eta$ measure the integral defining $B_\eta(x)$ exists and $G_{\eta,\theta}(\theta\cdot x)\in(0,1)$ for almost every direction. For any $x,y$ in this set, monotonicity of each rearrangement gives $(B_\eta(x)-B_\eta(y))\cdot(x-y)\ge0$. Consequently
\[
 |E_h(x)-E_h(y)|\ge(1-h/2)|x-y|.
\]
The inverse on the image is Lipschitz, so $\eta^+=(E_h)_\#\eta$ is absolutely continuous. By \eqref{eq:upper} and the triangle inequality,
\begin{align*}
 F(\eta^+)&\le F(\eta)-h(1-h/4)\|v_\eta\|_{L^2(\eta)}^2,\\
 M_p(\eta^+)&\le(1-h/2)M_p(\eta)+hM_p(\rho).
\end{align*}
Starting at $\nu^0=\nu_0$, define $\nu^{k+1}=(E_h)_\#\nu^k$, with $E_h$ evaluated at $\eta=\nu^k$ at each step. The moment bound iterates to $M_p(\nu^k)\le\max(M_p(\nu_0),2M_p(\rho))$. The energy bound and $\norm{v_\eta}_{L^2(\eta)}^2\le 2F(\eta)$ give
\[
 W_2(\nu^{k+1},\nu^k)\le h\norm{v_{\nu^k}}_{L^2(\nu^k)}
 \le h\sqrt{2F(\nu_0)}.
\]

\emph{Absolute continuity in the limit.} Absolute continuity at each step alone allows concentration in a weak limit. To obtain a uniform bound, let $\mathcal T_k$ be the composition of the first $k$ updates on the set of full initial mass where each step satisfies its distance bound. The inverse on its image is $(1-h/2)^{-k}$-Lipschitz. A Lipschitz map in the plane increases area by at most the square of its Lipschitz constant, by the covering definition of Hausdorff measure. For an open set $O$ and $kh\le T$ this gives
\[
 |\mathcal T_k^{-1}(O)|\le (1-h/2)^{-2k}|O|\le e^{2T}|O|,
\]
where $|\cdot|$ denotes planar Lebesgue measure and we used $-\log(1-h/2)\le h$ for $0<h\le1$. Applying the absolute continuity of $\nu_0$ to the preimage, we obtain
\[
 \nu^k(O)=\nu_0(\mathcal T_k^{-1}(O))\le\omega_0(e^{2T}|O|),\qquad
 \omega_0(a)=\sup_{|E|\le a}\nu_0(E)\longrightarrow0
 \quad(a\downarrow0).
\]

Let $\nu_h(t)=\nu^{\lfloor t/h\rfloor}$. The $p$th moment bound gives relative compactness in $W_2$ by uniform integrability of second moments. Since $W_2(\nu_h(t),\nu_h(s))\le C(|t-s|+h)$, a diagonal subsequence on rational times converges locally uniformly in $W_2$ to a Lipschitz curve $\nu_t$ as $h\downarrow0$. At every finite time the open-set bound passes to the limit by Portmanteau, proving absolute continuity by outer regularity.

\emph{Passing to the limit in the flux.} For $\phi\in C_c^\infty(\R^2)$ let $\mathcal J_\phi(\eta)=\int\nabla\phi\cdot v_\eta\dd\eta$. Taylor expansion at one Euler step gives
\[
 \int\phi\dd(\nu^{k+1}-\nu^k)
 =h\,\mathcal J_\phi(\nu^k)
 +O_\phi\big(h^2\norm{v_{\nu^k}}_{L^2(\nu^k)}^2\big).
\]
Sum over $0\le k<\lfloor t/h\rfloor$ for $t\le T$. The uniform velocity bound controls the sum of the remainders and the flux integral over the last incomplete time interval of length at most $h$. Thus
\[
 \int\phi\dd(\nu_h(t)-\nu_0)
 =\int_0^t\mathcal J_\phi(\nu_h(s))\dd s+O_{\phi,T}(h).
\]
It remains to prove continuity of $\mathcal J_\phi$ under $W_2$ convergence among absolutely continuous laws.

Suppose $\eta_j\to\eta$ in $W_2$ and all these laws are absolutely continuous. Couple $X_j\sim\eta_j$ to a common $X\sim\eta$ so that $X_j\to X$ in $L^2$. For each $\theta$, $G_{\eta_j,\theta}$ converges uniformly to $G_{\eta,\theta}$ since $\eta_\theta$ is atomless. Hence $G_{\eta_j,\theta}(\theta\cdot X_j)\to G_{\eta,\theta}(\theta\cdot X)$ in probability. The limit lies in $(0,1)$ almost surely, and $G_{\rho,\theta}^{-1}$ is continuous there. It follows that
\[
 G_{\rho,\theta}^{-1}\big(G_{\eta_j,\theta}(\theta\cdot X_j)\big)
 \longrightarrow G_{\rho,\theta}^{-1}\big(G_{\eta,\theta}(\theta\cdot X)\big)
 \quad\text{in probability}.
\]
All these variables have law $\rho_\theta$, so their squares are uniformly integrable and convergence holds in $L^2$. The second moment of $\rho$ bounds the squared norms in every direction. By Jensen's inequality in the angular integral and dominated convergence, $v_{\eta_j}(X_j)\to v_\eta(X)$ in $L^2$. Since $\nabla\phi$ is bounded and Lipschitz, $\mathcal J_\phi(\eta_j)\to\mathcal J_\phi(\eta)$.

We can apply this continuity at each time since the open-set bound gave absolute continuity of $\nu_t$. The uniform velocity bound dominates the flux on $[0,T]$. Dominated convergence in time now gives the weak form of \eqref{eq:flow}, completing the construction.
\end{proof}
\endgroup

\Needspace{25\baselineskip}
\section{The outward velocity and discrete updates}\label{app:updates}

\paragraph{What the outward velocity supplies.}
Compare the corrected profile $U=U_0-\kappa\vartheta(\Phi)$ for $\kappa>0$ with $U_0$ itself. Both satisfy the strict axial sign on $\overline\Omega$. Since the source cutoff $\zeta$ is unchanged, we can choose one large $R$ and one small $\varepsilon>0$ to obtain the same source $\mu$ and two positive targets, denoted by $\rho_\kappa$ and $\rho_0$ respectively.

For $\rho_\kappa$ the velocity points outward on the transition band of $\chi$. For $\rho_0$ it vanishes there since $U_0$ is zero near the band. If the targets agreed, both monotone rearrangements would equal $G_{\rho_0,\theta}^{-1}\circ G_{\mu,\theta}$ everywhere for each $\theta$, giving the same velocity on the band. Thus $\rho_\kappa\ne\rho_0$.

For either target, $P$ vanishes near $\supp\mu$, so $v_\mu=0$ there and \eqref{eq:upper} gives the upper bound in \eqref{eq:quadratic}. Any mass reaching $\supp P$ travels at least $\operatorname{dist}(\supp P,\supp\mu)>0$. Thus the transport estimate of Section~\ref{sec:stability} and \eqref{eq:comparison} give the lower bound in \eqref{eq:quadratic} without using the sign on the band. Hence $\mu$ is critical for both targets, with losses given by \eqref{eq:loss-scale}. For $\rho_0$, however, \eqref{eq:band} fails wherever $\nabla\chi\ne0$. There is no positive margin to absorb a change of velocity at a nearby law. Stability for $\rho_0$ remains open.

\paragraph{Three discrete updates.}
The forward Euler step with exact angular averaging fixes $\mu$ for either target and every step size, since $v_\mu=0$ $\mu$-almost everywhere.

For either target, a minimizing movement step also fixes $\mu$ whenever $2hC_0<1$, with $C_0$ from \eqref{eq:quadratic} for that target. Indeed,
\[
 F(\nu)+\frac{W_2^2(\nu,\mu)}{2h}-F(\mu)
 \ge\left(\frac1{2h}-C_0\right)W_2^2(\nu,\mu).
\]
The right side is then positive for every $\nu\ne\mu$, so $\mu$ is the unique minimizer.

A single sampled direction can still move particles, as in stochastic slice matching \citep{li2026measure,thurin2026convergence}. For either target $\rho$, put $D_\theta(x)=(T_\theta(\theta\cdot x)-\theta\cdot x)\theta$. The cancellation is in the angular mean, while the mean squared displacement records the positive loss,
\[
 \int D_\theta(x)\dd\sigma(\theta)=0\quad(\mu\text{-a.e. }x),\qquad
 \int\!\!\int |D_\theta(x)|^2\dd\sigma(\theta)\dd\mu(x)
 =\SW_2^2(\mu,\rho)>0.
\]
\end{document}